\documentclass{article}

\usepackage{arxiv}

\usepackage[T1]{fontenc}
\usepackage[utf8]{inputenc}
\usepackage{microtype}
\usepackage{amsmath,amssymb}
\usepackage{graphicx}
\usepackage[font=small, labelfont=bf]{caption}
\usepackage{booktabs}
\usepackage[numbers,sort&compress]{natbib}
\usepackage{IEEEtrantools}

\usepackage[hidelinks]{hyperref}
\usepackage{xspace}
\usepackage{tikz}
\usetikzlibrary{arrows.meta}

\newcommand{\agxcave}{AGX Cave\xspace}
\newcommand{\taskname}[1]{\textit{#1}}

\title{\agxcave{}: A Physics-Based Learning Framework for Autonomous Heavy Machinery and Mobile Robots}
\author{%
    Karam Daaboul\textsuperscript{1} \quad
    Viktor Wiberg\textsuperscript{2} \quad
    Erik Wallin\textsuperscript{2} \quad
    Daniel Lindmark\textsuperscript{2} \\
    \bfseries Anna Johansson\textsuperscript{2} \quad
    Nikolaos Iakovidis\textsuperscript{2} \quad
    Gerhard Neumann\textsuperscript{3} \quad
    Martin Servin\textsuperscript{4} \\[0.6em]
    \normalfont\small\textsuperscript{1}FZI Research Center for Information Technology, Karlsruhe, Germany \\
    \normalfont\small\textsuperscript{2}Algoryx AB, Ume\aa, Sweden \\
    \normalfont\small\textsuperscript{3}Karlsruhe Institute of Technology (KIT), Karlsruhe, Germany \\
    \normalfont\small\textsuperscript{4}Department of Physics, Ume\aa\ University, Ume\aa, Sweden
}
\date{}

\begin{document}

\bstctlcite{agxcave-ieee-style}

\maketitle

\begin{abstract}
Robot learning for machines operating in complex physical environments requires simulation of coupled dynamics, contact, and material deformation.
Integrating such models into learning environments, however, demands expertise in both computational physics and robotics.
\agxcave is a framework that connects physics-based simulation with configurable robot-learning environments.
Built on AGX Dynamics and OpenPLX, it separates reusable physical models and robot assets from scene composition, task definitions, and learning workflows.
The framework supports articulated machines interacting with objects and deformable terrain, as illustrated through RL and imitation learning in applications ranging from robotic manipulation and locomotion to forestry, space robotics, and excavation.
In simulation, excavation experiments show how soil properties affect learned bucket-filling behaviour and rock-capturing success.
For repeated truck loading, a high-level policy selects among independently trained RL policies to solve a long-horizon task in which each scoop reshapes the pile for the next.
For humanoid locomotion, training on yielding ground produces a gait better adapted to changes in support as the foot deforms the ground.
\agxcave thus provides a common framework for investigating robot learning in settings where physical interactions are central to the task.

\smallskip
\agxcave is open source on GitHub: \url{https://github.com/Algoryx/agxcave}
\end{abstract}

\vspace{12pt}
\begin{quote}
    \centering
    \begin{tikzpicture}
    \clip (0,0.025\linewidth) rectangle (\linewidth,0.5\linewidth);
    \node[inner sep=0pt, outer sep=0pt, anchor=south] at (0.5\linewidth,0)
        {\includegraphics[width=1.003\linewidth]{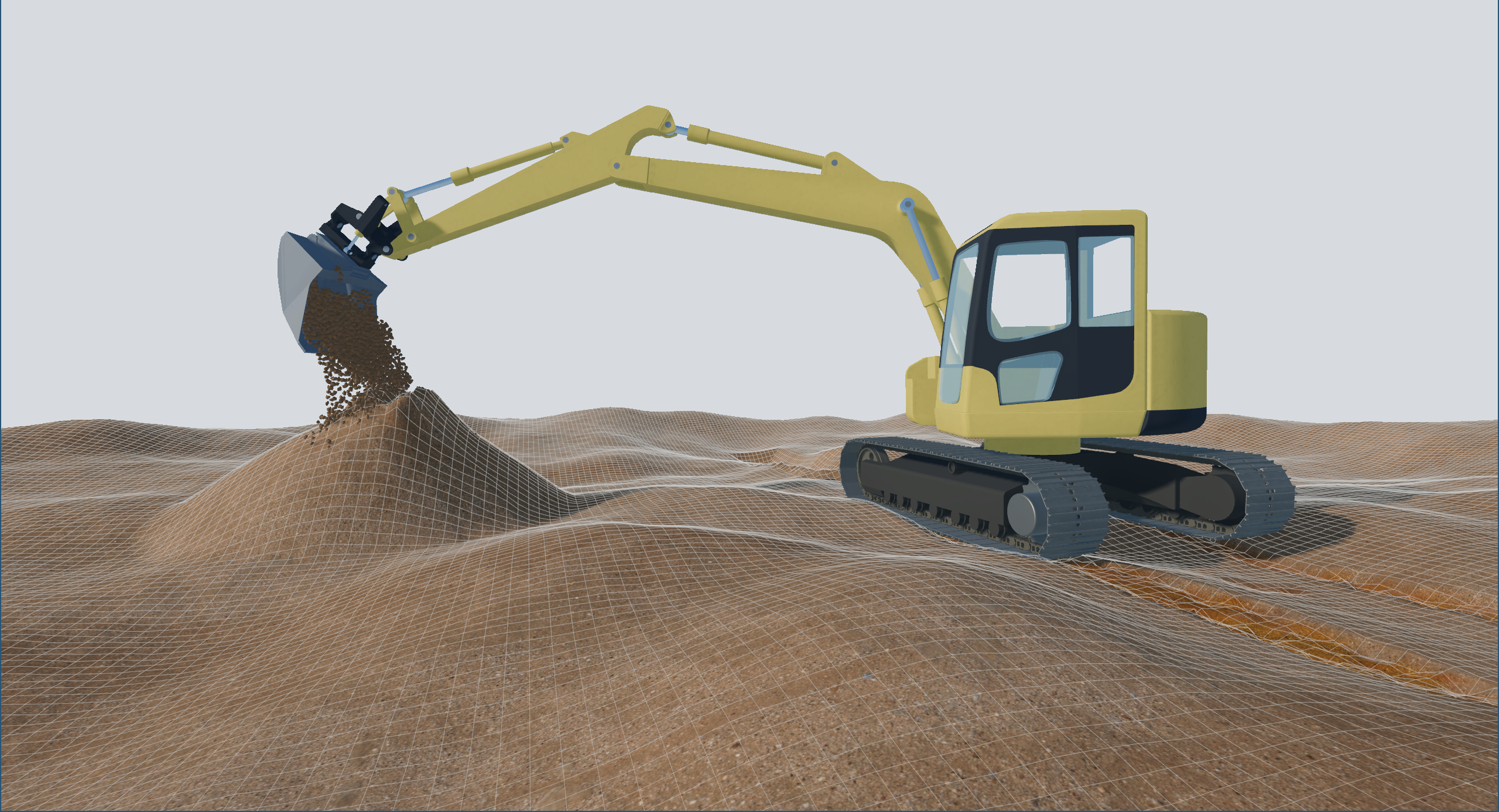}};
\end{tikzpicture}%
\par
\end{quote}
\clearpage

\section{Introduction}
\label{sec:introduction}

Robot control policies must account for the physical interactions that determine a machine's response to its actions.
Physics-based simulation allows researchers to train and evaluate such policies through simulated interaction, reducing the need for costly and potentially hazardous physical experiments.
Gym~\cite{brockman2016gym} and its successor Gymnasium~\cite{towers2025gymnasium} provide standard interfaces between reinforcement learning environments and learning algorithms.
Building on these standard interfaces, frameworks such as Isaac Lab~\cite{mittal2025isaaclab} and ManiSkill~\cite{tao2025maniskill3} provide reusable robot models and configurable simulation tasks, making simulation-based robot learning more accessible.

Applying robot learning to more complex machines and physical interactions places additional demands on simulation.
Heavy construction machinery commonly combines articulated mechanisms with closed kinematic chains, coupled actuation, and interactions with terrain, materials, and objects.
Excavation involves the deformation and displacement of soil, changing contact conditions, and the manipulation of embedded rocks.
Forestry machines combine rough-terrain mobility with contact-rich log handling using complex crane manipulators.
Lunar rover mobility depends on wheel slip, sinkage, and suspension response under reduced gravity.
Across these applications, learning environments must capture the coupled behaviour of the machine and its working environment.

Existing simulation technology can model machine-environment interaction, but integrating the models into robot-learning environments requires expertise in computational mechanics, numerical simulation, and application-specific modelling.
Separating development of simulation models from learning-task formulation allows computational physics specialists to develop the models while robotics and artificial intelligence researchers focus on control policies through defined interfaces.

\agxcave is a robot-learning framework for researchers who require detailed physics-based simulation models of complex machines interacting with terrain, materials, and objects.
It integrates the multibody, contact, and material simulation capabilities of AGX Dynamics~\cite{agxdynamics} with OpenPLX-based physics models~\cite{openplx}.
A manager-based environment architecture inspired by Isaac Lab organises learning environments into reusable robot assets, simulation scenes, and learning tasks.
The learning environments follow the Gymnasium API and connect to established reinforcement learning and imitation learning workflows, with support for demonstration collection and policy evaluation.

To illustrate the framework's applicability, we present learning environments for excavation, forestry, lunar rover navigation, robotic manipulation, humanoid locomotion, and bulk material loading.
Beyond RL, we demonstrate imitation learning by training ACT policies~\cite{zhao2023act} for an industrial pick-and-place task using human demonstrations, and compare the motion of the simulated robot with that of its physical counterpart.
Our primary focus, however, is on learning tasks involving complex terrain interactions, with experiments on digging, rock extraction, and repeated truck loading, complemented by a study of humanoid locomotion on rough, deformable terrain.
We evaluate trained policies to investigate how physical interactions shape learned behaviour, how performance depends on physical conditions, and how robots can accomplish tasks while progressively reshaping their environment.

\section{Related Work}
\label{sec:related-work}
Isaac Lab provides the closest architectural precedent for \agxcave through its manager-based environment design.
It integrates configurable robot assets, sensors, and tasks with GPU-parallel simulation and workflows for reinforcement and imitation learning~\cite{mittal2025isaaclab}.
ManiSkill3 similarly exploits GPU-parallel simulation and rendering, with an emphasis on generalisable manipulation~\cite{tao2025maniskill3}.
While both frameworks advance large-scale robot learning, their studies give little attention to complex machinery and tasks involving the deformation and displacement of terrain.

For excavation, TERA combines Unity and AGX Dynamics to simulate a tracked excavator interacting with deformable soil, but leaves policy training outside its scope~\cite{aluckal2025tera}.
In related work on earthmoving control, reinforcement learning was used to train a bucket-filling policy for an underground wheel loader simulated in AGX Dynamics~\cite{backman2021}.
Bucket filling has also been studied on a 12-tonne hydraulic excavator using a policy trained with an analytical soil model based on the fundamental equation of earthmoving (FEE).
The study demonstrated sim-to-real transfer by deploying the learned bucket-filling controller on a physical excavator and integrating it into an autonomous planning system that excavated a complete trench~\cite{egli2024bucketFilling}.
Where the FEE-based model estimates digging resistance, multiscale terrain models can also track the motion and deposition of excavated soil~\cite{servin2021terrain}.

Excavators can also use standard digging buckets to extract rocks.
In one rock-capturing study, a policy trained in AGX Dynamics with deformable terrain was evaluated in simulation on previously unseen rocks and materials~\cite{molaei2026rockCapture}.
A similar study using an FEE-based soil model and sparse lidar observations demonstrated successful extraction of irregular boulders on the same Menzi Muck M545 excavator used in the trenching demonstration~\cite{gruetter2026boulderExcavation}.
The study identifies unmodelled interactions between rocks and soil, and the accumulation of soil in the bucket, as factors contributing to failures on the physical machine.

Grasping logs poses a similar manipulation challenge in forestry, where forwarders must also navigate rough forest terrain.
Simulation studies have explored energy-efficient grasping of logs with known poses~\cite{andersson2021reinforcement}, benchmarked learned single-log grasping~\cite{vu2025logGrasping}, and investigated multi-log grasping using virtual visual servoing~\cite{wallin2024multiLogGrasping}.
On a physical forestry crane, policies trained in simulation selected grasp targets from point clouds, while a rule-based controller executed the grasp and loading sequence~\cite{sideris2026graspTargeting}.
For forwarder mobility, deep reinforcement learning has been used to navigate to target poses on simulated forest terrain~\cite{wiberg:2021:crt} and to train a controller for throttle, steering, and active suspension that was transferred to a physical forwarder~\cite{wiberg2024sim}.

Navigating rough, deformable terrain is also a challenge on the Moon.
One study used OpenPLX and AGX Dynamics to develop the rover design and controller together, demonstrating navigation with a learned driving policy~\cite{lindmark2025integrated}.
In simulated lunar construction, behaviour trees coordinated an excavator and a dump truck to evaluate work time and energy use~\cite{linde2025simulation}.

For legged robots, yielding ground changes how the feet support and propel the body at each step, affecting gait and balance.
A discrete-element contact model accounting for non-uniform force distributions across the foot has been used to train bipedal locomotion policies that adapt to surfaces of varying stiffness~\cite{luo2026mild}.
Similarly, a granular contact model based on three-dimensional resistive force theory enabled successful locomotion on physical granular terrain under conditions where policies trained with rigid contact models failed~\cite{kamohara2026gm}.
Both studies demonstrate the benefits of modelling foot--terrain interactions during training, although neither training model explicitly tracks changes to the terrain surface left by previous footsteps.

The application studies reviewed here show how detailed physics models support learning for specific control problems, in several cases with transfer to hardware.
The remaining gap is the lack of a common framework for reusing these models across robot-learning tasks.

\begin{figure}[!b]
    \centering
    \input{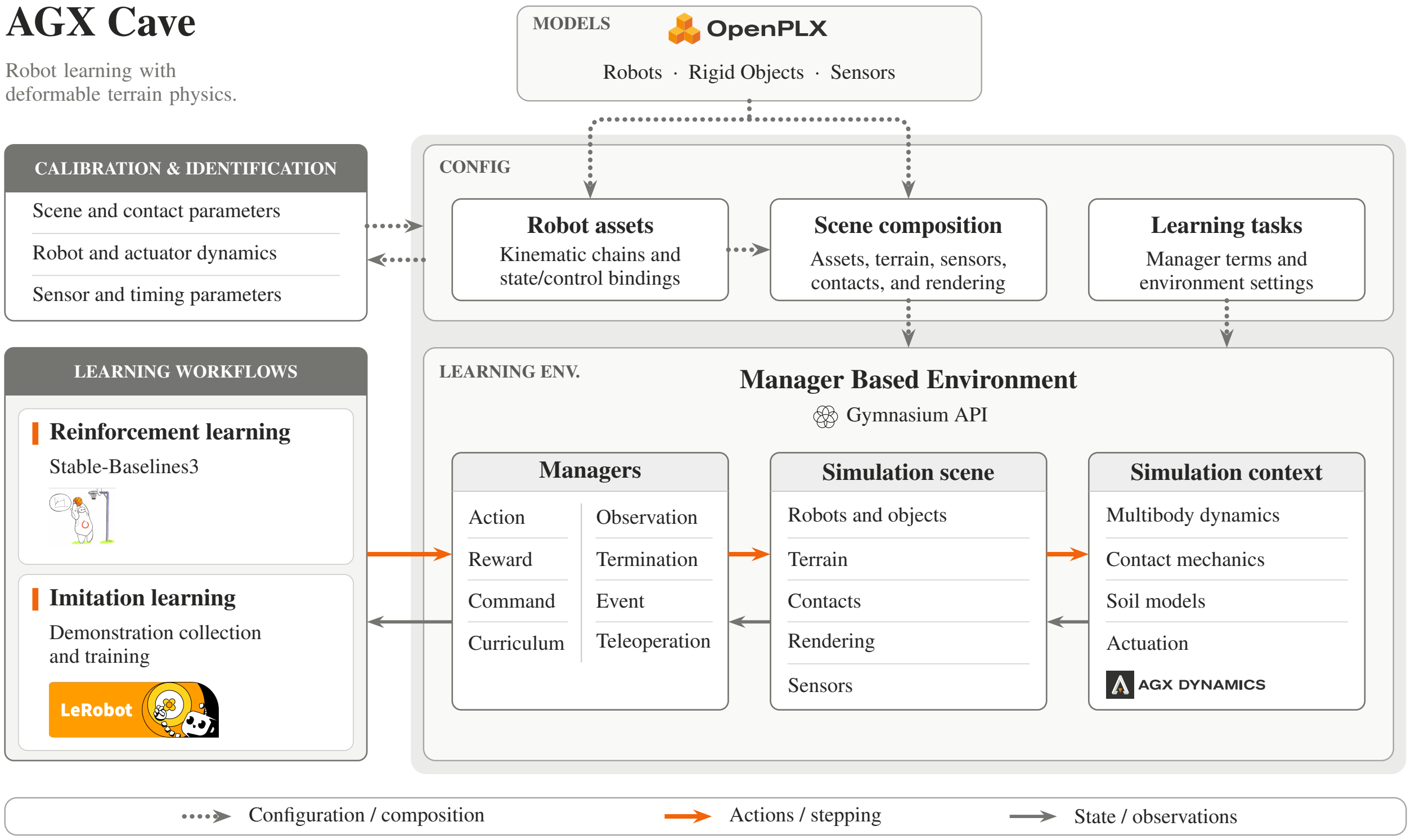}
    \caption{Architecture of \agxcave.
    The scene combines reusable simulation models with terrain, sensors, and contact settings.
    The environment coordinates task managers and physics stepping, and connects to learning workflows through the Gymnasium interface and workflow adapters.}
    \label{fig:agxcave-architecture}
\end{figure}

\section{The \agxcave Framework}
\label{sec:framework}

Filling an excavator bucket with soil and lifting a rock pose different learning problems, yet share many components.
Both tasks may reuse the same excavator model, actions, and observations of the machine state, while defining rewards, additional observations, and termination conditions specific to their respective objectives.
\agxcave separates the configuration of assets, scene composition, and learning tasks to support reuse at different levels, see Figure~\ref{fig:agxcave-architecture}.
Together, the configurations define learning environments that implement the Gymnasium API for compatibility with external learning workflows.

A learning environment consists of a scene, a simulation context that advances the physical state, and managers that turn the scene into a learning task, following the architecture of Isaac Lab~\cite{mittal2025isaaclab}.
The scene configuration defines which entities populate the simulation, including robot assets, terrain, objects, and sensors, and how physical materials interact on contact.
The managers organise and execute reusable task terms that connect the control policy to the entities in the scene, while the manager-based environment coordinates stepping and resetting.

Upon reset, the observation manager constructs the initial policy input from the robot state and sensor measurements, as defined by the observation terms in the learning task.
Observations are organised into groups that can contain different types of information, such as state vectors or images, with optional support for noise and observation history.
Groups also support asymmetric actor--critic architectures by separating the observations of an actor from those of a critic that has access to privileged information.
The policy receives the observations and outputs an action, which the action manager translates into control commands for the robot assets.
The simulation context advances the physical state in response to the control commands, and the observation manager constructs the next observation.

At each environment step, the reward manager computes rewards for training the policy, and the termination manager determines whether an episode should end.
Optional managers augment the learning environment with task commands, curricula, events that modify the scene, such as domain randomisation, and teleoperation for data collection or human-in-the-loop intervention.

By separating task formulation from physical modelling, \agxcave enables the use of physical models developed independently of the learning framework.

\subsection{Physics Models and Assets}
\label{sec:models-assets}
A simulation model describes the physical properties and behaviour of a component.
An asset makes that model available in a scene, with interfaces to initialise it, read its state, and control it where applicable.

OpenPLX~\cite{openplx} is a declarative language for defining robots, rigid objects, and sensor models from reusable components and their connections.
When \agxcave loads an OpenPLX model, it maps the model's definitions and resources to simulation objects in AGX Dynamics, which computes multibody dynamics, contact, actuation, and material interactions.

OpenPLX supports importing model descriptions from multiple external formats, including the Unified Robot Description Format (URDF), and extending them with physical components, actuation models, and signal interfaces.
An \agxcave scene can combine assets from OpenPLX models with entities that users configure directly through the framework's interface.
Terrain relies exclusively on direct configuration, while sensors and rigid objects support both approaches.
Rigid-object assets support primitive shapes, mesh-based geometries, and collections of bodies, allowing scenes to include objects such as rocks, logs, and industrial parts.

\subsubsection{Robot Assets}
\label{sec:robot-assets}
Robot assets combine an OpenPLX physics model with interfaces for initialisation, resetting, state access, and control.
Current robot assets include excavators, forwarders, rovers, manipulators, humanoids, and cranes, with wheel loaders and bulldozers planned for future releases.

Domain experts compose and specialise OpenPLX definitions using concepts from their application domain.
For example, an excavator model can comprise a boom, stick, bucket, undercarriage, and cylinder actuators, with reusable definitions specifying the underlying rigid bodies and constraints.
Alongside the physical model, OpenPLX defines a signal interface that exposes actuator inputs and model outputs to external software.
The interface can match the commands and measurements of the corresponding physical machine.

To use an OpenPLX model in a learning task, a robot asset connects its joint controllers to the model's input signals and exposes joint states and other declared outputs.
The asset provides access to kinematic chains and handles differences between joint and actuator coordinates, as in hydraulic excavator linkages with closed kinematic loops.
It also manages the initial pose and joint configuration, restoring them at each episode reset.
Robot-specific implementations extend the common asset interface, for example by providing vehicle speed and steering control for mobile machinery.

The asset interfaces allow \agxcave to integrate independently developed OpenPLX models without reimplementing their physics.
Once configured, a robot asset can serve multiple learning tasks.

\subsubsection{Materials and Contact Interactions}
\label{sec:scene-materials}
Physical materials assigned to collision geometries identify the materials involved in contact.
OpenPLX models define their own physical materials, while \agxcave creates materials when constructing objects and terrain directly.
Contact materials specify how pairs of physical materials interact, including their friction, restitution, and compliance.
Defining contact materials at the scene level allows assets and terrain to interact under different contact conditions without changing their underlying models.

\subsubsection{Terrain}
\label{sec:scene-terrain}
\begin{figure}[!hb]
    \centering
    \input{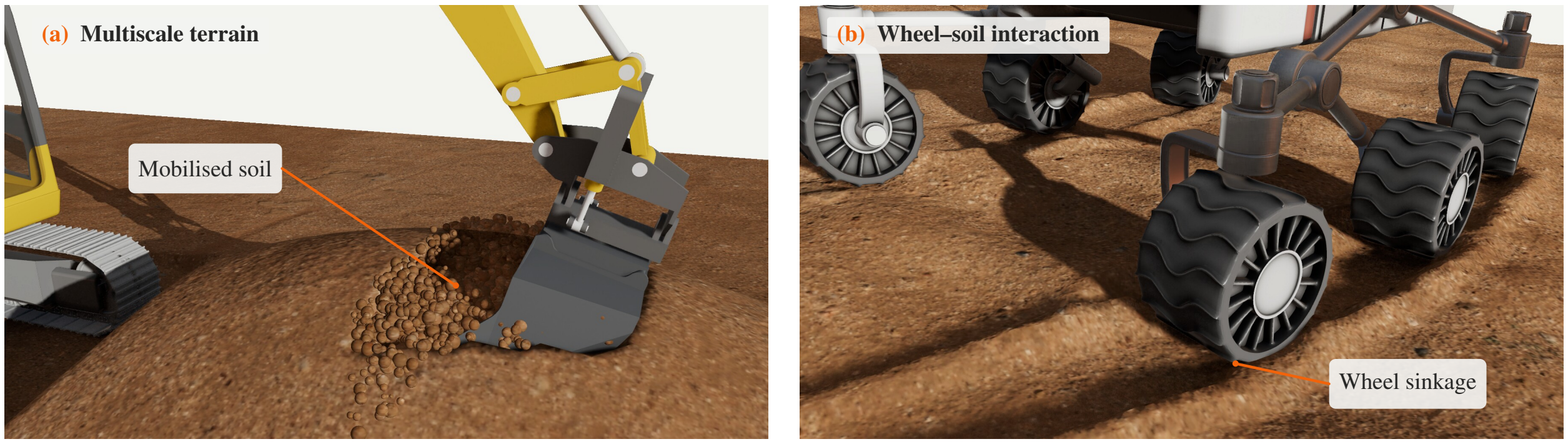}
    \caption{Terrain interaction models.
    (a) The deformable terrain model captures soil deformation, material transport, and reaction forces on the tool.
    (b) The wheel--soil interaction model integrates terramechanics with multibody dynamics, relating sinkage and slip to traction and motion resistance.}
    \label{fig:terrain-interactions}
\end{figure}

\agxcave supports rigid and deformable terrain, with specialised models for tool--soil and wheel--soil interactions.
All terrain models support heightfield surfaces with procedurally controlled slope and roughness or topography from external data, such as scans of excavation worksites or forestry harvesting areas.
Figure~\ref{fig:terrain-interactions} illustrates soil mobilisation during excavation and wheel--soil interaction during rover navigation.

\paragraph*{Rigid terrain.}
A fixed terrain surface is suitable for tasks where soil deformation has little effect on robot motion, such as locomotion in urban settings.
Contact materials govern the interaction between the terrain and robot geometries, such as wheels, feet, or tracks, through properties including Young's modulus, friction coefficients, and restitution.

\paragraph*{Tool--terrain interaction.}
During excavation, grading, and soil loading, tools reshape the ground while collecting, pushing, or depositing material.
Modelling such operations requires capturing both the flow of soil and its dynamic interaction with the machine.

For computational efficiency, AGX Dynamics provides a multiscale model of deformable terrain~\cite{servin2021terrain}.
The central idea is to resolve the soil at different scales depending on its state of motion.
Resting soil is represented by a voxel grid beneath a heightfield surface, with each voxel storing mass, compaction, and material properties.
As a digging tool advances into the terrain, the model predicts a local zone of shear failure and resolves the soil within it primarily as particles.
Aggregate bodies represent the macroscopic dynamics of the moving soil and couple it to the machine through multibody dynamics and contact mechanics.
An additional constraint accounts for the penetration resistance at the cutting edge.
The particle dynamics describe the flow of soil during excavation, transport, and dumping.
As particles settle on the terrain surface, they merge back into the voxel representation.
The multiscale approach captures the coupled dynamics of the machine and soil without resolving the entire terrain at particle scale.

Bulk mechanical properties, including density, cohesion, and internal friction angle, characterise the soil, while contact properties govern how the soil interacts with the tool.
To obtain physically meaningful combinations of soil properties, \agxcave supports loading soil presets from AGX Terrain's material library.
The material presets provide consistent bulk and particle properties, which serve as a starting point for configuring task-specific soil conditions or randomising selected parameters.

\paragraph*{Wheel--terrain interaction.}
While standard wheel contacts in AGX Terrain account for soil compaction beneath wheels, they lack explicit wheel-specific relations between slip, sinkage, and soil stresses.
A dedicated wheel--terrain interaction model provides such relations to describe how slip and sinkage affect available traction and motion resistance, and hence how effectively wheel rotation produces forward motion on deformable soil.
\footnote{A separate paper detailing the wheel--soil interaction model and its implementation is in preparation.}

As the wheel presses into the soil, the model estimates its sinkage and contact region from the local terrain surface.
Bekker--Wong or Bekker--Wong--Reece pressure--sinkage relations connect this sinkage to the normal stress beneath the wheel~\cite{bekker1969terrain,wong1967rigidwheel}, while Janosi--Hanamoto relations connect shear displacement to shear stress as the wheel moves relative to the soil~\cite{janosi1961drawbar}.
Soil parameters, including cohesion, internal friction angle, and pressure--sinkage coefficients, determine the resulting stress distributions.
The model integrates the stresses over the contact region to obtain an upper bound on the normal contact force and force and torque limits for traction, compaction resistance, rolling resistance, and lateral forces.

With terrain deformation enabled, the model also predicts soil displacement around the wheels as a function of sinkage and slip ratio, forming ruts and lateral ridges along the wheel paths.

\subsubsection{Sensors}
\label{sec:scene-sensors}

\begin{figure}[!hb]
    \centering
    \input{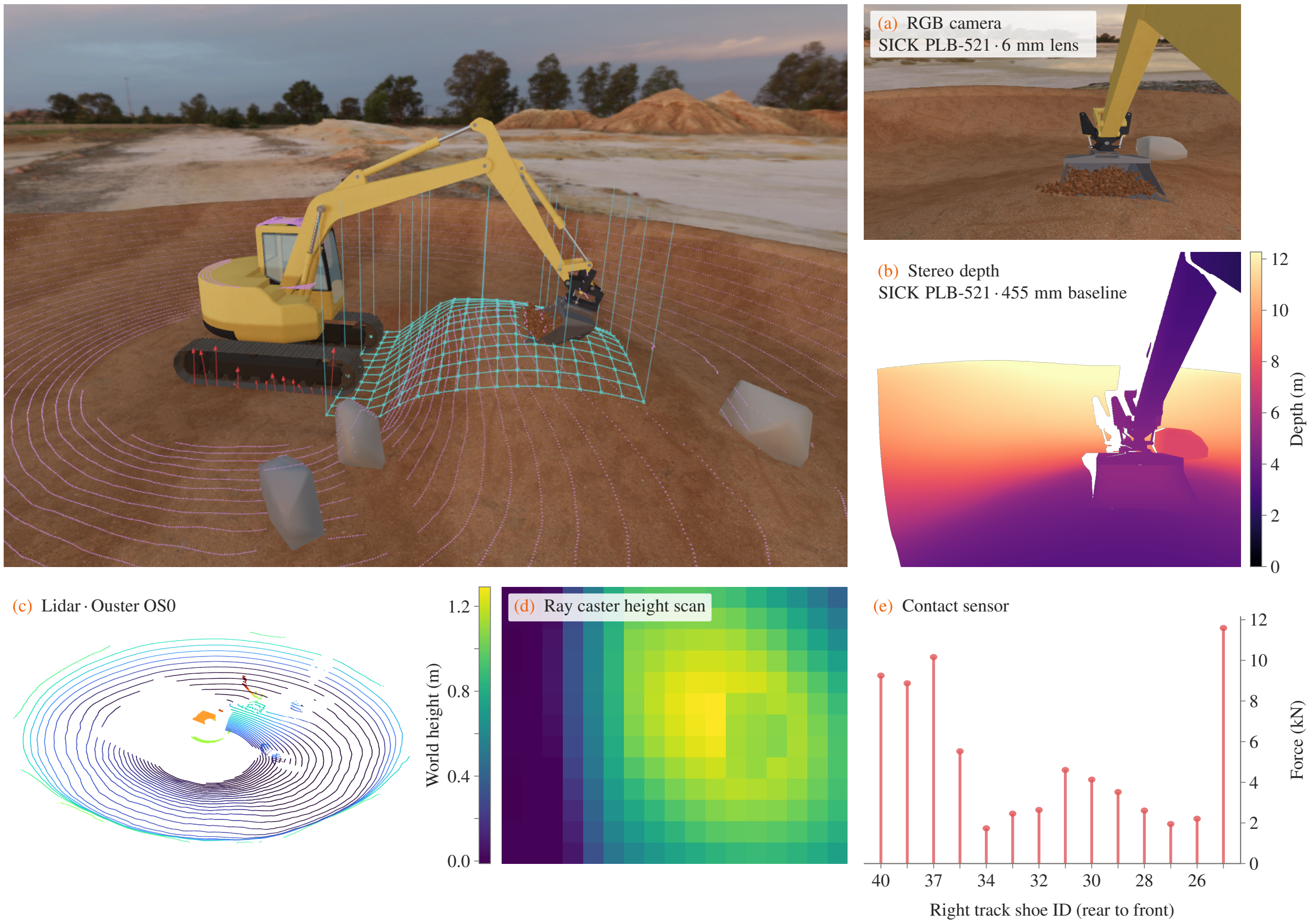}
    \caption{Simulated sensor outputs in an example excavation scene.
    The overview overlays lidar returns in purple, terrain-sampling locations in cyan, and contact-force arrows in red.
    Contact-force vectors are projected onto the track's vertical longitudinal plane and visualised using a common linear scale.
    Each stem in the contact-force plot shows the magnitude of the full three-dimensional net ground reaction on one loaded shoe of the right track.
    White regions in the stereo-depth image mark invalid depth measurements.
    The lidar cloud accumulates returns over a 0.2~s sweep, with colours indicating world height.
    The ray caster height scan shows ideal terrain-height measurements on a grid aligned to the cabin's forward direction.}
    \label{fig:agxcave-sensors}
\end{figure}

\agxcave has two kinds of sensors for the robot and its surroundings: models of sensing hardware and ideal state measurements. 
Figure~\ref{fig:agxcave-sensors} illustrates representative sensor outputs in an excavation scene.

Lidar sensors use AGX Dynamics' GPU-accelerated ray tracing to generate point clouds with intensity measurements.
The models emit rays according to a specified scanning pattern and compute returns from scene geometry and surface reflectance~\cite{agxsensormanual}.
Besides generic scanning patterns, \agxcave includes models of the Ouster OS0, OS1, and OS2, and the same interface can be extended to accommodate additional AGX Sensor models, such as the Livox Avia and Mid360.

Camera models combine a lens system with a detector and shutter, with configurable focal length, aperture, exposure, and image resolution~\cite{agxsensormanual}.
In \agxcave, camera assets specify mounting geometry, optical and detector characteristics, and whether the output is colour, depth, or stereo depth.
Stereo-depth camera models also specify the baseline, the horizontal separation between the two viewpoints.
The reusable camera assets include OpenPLX models of the SICK PLB-521 and PLB-522.
As with the lidar interface, further camera models can be added, here through OpenPLX definitions.

Alongside the hardware models, ideal measurements take the robot's state and its interaction with the scene directly from the simulation, without modelling the underlying sensing hardware.
Joint positions and velocities, together with body poses and velocities, give proprioceptive information in this way, and an ideal inertial measurement unit (IMU) interface returns noise-free pose and motion measurements.
To monitor loads during grasping and tool use, \agxcave includes an ideal six-axis force--torque sensor.
The sensor measures the reaction wrench transmitted through a fixed joint, such as the connection between a robot wrist and its gripper, and expresses it in a specified sensor frame.\footnote{AGX Dynamics additionally provides accelerometer, gyroscope, magnetometer, composite IMU, and linear and rotary encoder models~\cite{agxsensormanual}. Integration of these hardware models into \agxcave is planned.}

Ideal geometric sensors measure scene geometry directly, without a perception pipeline.
In tasks such as navigation and excavation, height scanners sample the terrain surface and return local heightmaps that a physical robot would otherwise need to reconstruct from sensor measurements.
A configurable ray caster uses the AGX ray-tracing backend to obtain more general geometric measurements with custom ray patterns or a pinhole-camera grid.
It returns hit positions and distances, optionally with intensity measurements and user-assigned class labels, allowing tasks to obtain range images or labelled scene observations without modelling a particular sensor device.

Contact sensors complement geometric observations by measuring net contact forces on selected robot bodies.
The force measurements can also be used as privileged information during training, for example as observations for a critic or a teacher policy.

\subsection{Actuation}
\label{sec:actuation}
\begin{figure}[!hb]
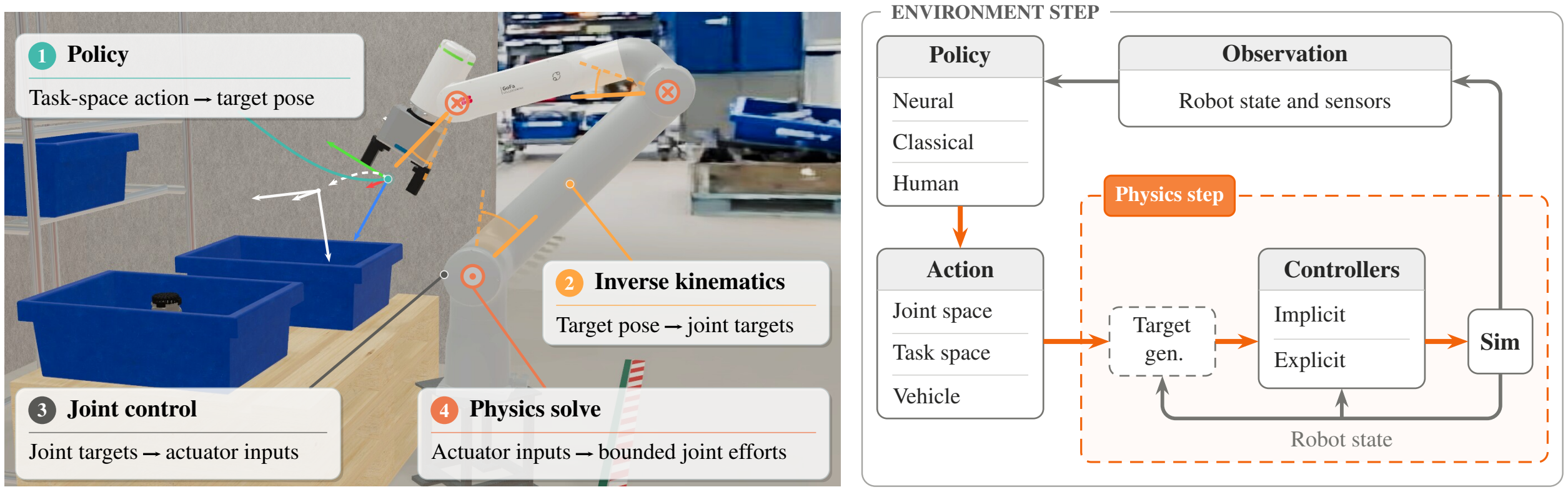

    \centering
\begingroup%
\input{figures/wara-control-workflow/figure-settings.tex}%
\definecolor{loopOrange}{HTML}{F2630A}%
\definecolor{loopInk}{HTML}{262625}%
\definecolor{loopGrey}{HTML}{A3A39E}%
\definecolor{loopOutline}{HTML}{747470}%
\definecolor{loopPaper}{HTML}{F4F4F2}%
\newsavebox{\agxcaveControlScene}%
\sbox{\agxcaveControlScene}{%
    \resizebox{\agxcaveControlSceneWidthCm cm}{!}{\input{figures/wara-control-workflow/workflow.tikz}}%
}%
\pgfmathsetmacro{\loopImageHeight}{(\ht\agxcaveControlScene+\dp\agxcaveControlScene)/1cm}%
\def\loopDiagramOffset{7.047}%
\def\loopFrameRight{11.475}%
\pgfmathsetmacro{\loopWidthScale}{(\linewidth-.3pt)/((\loopDiagramOffset+\agxcaveControlScale*\loopFrameRight)*1cm)}%
\begin{tikzpicture}[
    x=1cm,y=1cm, scale=\loopWidthScale, transform shape,
    font=\rmfamily\fontsize{\agxcaveControlBodySize}{\agxcaveControlBodyLeading}\selectfont, text=loopInk,
    panel/.style={draw=loopOutline, fill=white, rounded corners=3pt, line width=.5pt},
    heading/.style={font=\rmfamily\bfseries\fontsize{\agxcaveControlHeadingSize}{\agxcaveControlHeadingLeading}\selectfont},
    detail/.style={font=\rmfamily\fontsize{\agxcaveControlBodySize}{\agxcaveControlBodyLeading}\selectfont, align=left},
    section/.style={anchor=west, inner xsep=0pt, text=loopInk!75,
        font=\rmfamily\bfseries\fontsize{7.5}{9.5}\selectfont},
    flow/.style={draw=loopOrange, line width=1.5pt,
        -{Stealth[length=2.2mm,width=1.6mm]}},
    feedback/.style={draw=loopOutline, line width=1.1pt, rounded corners=4pt,
        -{Stealth[length=2mm,width=1.4mm]}}
]
\node[inner sep=0pt,outer sep=0pt] at ({\agxcaveControlSceneWidthCm/2},.881)
    {\usebox{\agxcaveControlScene}};

\begin{scope}[xshift=\loopDiagramOffset cm, scale=\agxcaveControlScale, transform shape]
\def\loopFlowGap{.575}
\pgfmathsetmacro{\loopFrameTop}{(.881+\loopImageHeight/2)/\agxcaveControlScale}
\pgfmathsetmacro{\loopFrameBottom}{(.881-\loopImageHeight/2)/\agxcaveControlScale}
\pgfmathsetmacro{\loopUpperY}{\loopFrameTop-.32-.6}
\pgfmathsetlengthmacro{\loopObservationShift}{(\loopUpperY-2.75)*1cm}
\draw[draw=loopOutline!65, rounded corners=4pt, line width=.45pt]
    (2.2,\loopFrameBottom) rectangle (\loopFrameRight,\loopFrameTop);
\node[section, fill=white, inner sep=4pt] at (2.44,\loopFrameTop) {ENVIRONMENT STEP};
\draw[draw=loopOrange, fill=loopOrange!3, rounded corners=3pt,
    dash pattern=on 4pt off 2.5pt, line width=.6pt]
    (5.1,{\loopFrameBottom+.32}) rectangle (11.275,1.85);
\node[anchor=west, draw=loopOrange, fill=loopOrange!80, text=white,
    rounded corners=2pt, inner sep=4pt, line width=.6pt,
    font=\rmfamily\bfseries\fontsize{8}{10}\selectfont]
    at (5.4,1.85) {Physics step};

\pgfmathsetmacro{\loopPolicyBottom}{\loopUpperY+.6-2.25}
\pgfmathsetlengthmacro{\loopPolicyShift}{\loopPolicyBottom*1cm}
\begin{scope}[yshift=\loopPolicyShift]
\path[fill=white,rounded corners=3pt] (2.4,0) rectangle (4.6,2.25);
\begin{scope}
    \clip[rounded corners=3pt] (2.4,0) rectangle (4.6,2.25);
    \fill[loopGrey!18] (2.4,1.7) rectangle (4.6,2.25);
\end{scope}
\draw[draw=loopOutline,rounded corners=3pt,line width=.5pt]
    (2.4,0) rectangle (4.6,2.25);
\draw[loopGrey!65,line width=.3pt] (2.4,1.7) -- (4.6,1.7);
\node[heading] at (3.5,1.975) {Policy};
\foreach \y/\name in {1.4/Neural,.85/Classical,.3/Human}{
    \node[detail,anchor=west,inner sep=0pt] at (2.6,\y) {\name};
}
\foreach \y in {1.125,.575}{
    \draw[loopGrey!50,line width=.3pt] (2.6,\y) -- (4.4,\y);
}
\end{scope}
\coordinate (policySouth) at (3.5,\loopPolicyBottom);

\begin{scope}[yshift=.1cm]
\foreach \x/\w/\bottom/\height/\title in {2.4/2.2/-1.2/2.25/Action,7.45/2.2/-.8/1.85/Controllers}{
    \path[fill=white, rounded corners=3pt] (\x,\bottom) rectangle +(\w,\height);
    \begin{scope}
        \clip[rounded corners=3pt] (\x,\bottom) rectangle +(\w,\height);
        \fill[loopGrey!18] (\x,.5) rectangle +(\w,.55);
    \end{scope}
    \draw[draw=loopOutline, rounded corners=3pt, line width=.5pt]
        (\x,\bottom) rectangle +(\w,\height);
    \draw[loopGrey!65, line width=.3pt] (\x,.5) -- (\x+\w,.5);
    \node[heading] at (\x+\w/2,.775) {\title};
}
\foreach \y/\name in {.2/Joint space,-.35/Task space,-.9/Vehicle}{
    \node[detail, anchor=west, inner sep=0pt] at (2.6,\y) {\name};
}
\foreach \y in {-.075,-.625}{
    \draw[loopGrey!50, line width=.3pt] (2.6,\y) -- (4.4,\y);
}
\node[panel, detail, align=center, text width=1.1cm, inner xsep=.15cm, inner ysep=4pt,outer sep=0pt,
    minimum height=.9cm, dash pattern=on 3pt off 2pt]
    (targets) at ({4.9+\loopFlowGap+.7},-.18) {Target\\gen.};
\node[detail, anchor=west, inner sep=0pt] at (7.65,.15) {Implicit};
\draw[loopGrey!50, line width=.3pt] (7.65,-.15) -- (9.45,-.15);
\node[detail, anchor=west, inner sep=0pt] at (7.65,-.45) {Explicit};
\node[panel, heading, minimum width=.85cm, minimum height=.85cm,
    inner sep=3pt,outer sep=0pt] (simulation) at ({9.65+\loopFlowGap+.425},-.18) {Sim};
\end{scope}

\begin{scope}[xshift=-.3cm,yshift=\loopObservationShift]
\path[fill=white, rounded corners=3pt] (5.9,2.15) rectangle (10.3,3.35);
\begin{scope}
    \clip[rounded corners=3pt] (5.9,2.15) rectangle (10.3,3.35);
    \fill[loopGrey!18] (5.9,2.90) rectangle (10.3,3.35);
\end{scope}
\draw[draw=loopOutline, rounded corners=3pt, line width=.5pt]
    (5.9,2.15) rectangle (10.3,3.35);
\draw[loopGrey!65, line width=.3pt] (5.9,2.90) -- (10.3,2.90);
\node[heading] at (8.1,3.125) {Observation};
\node[detail, align=center, inner sep=0pt] at (8.1,2.5) {Robot state and sensors};
\end{scope}

\draw[flow] (policySouth) -- (3.5,1.15);
\begin{scope}[yshift=.1cm]
\draw[flow] (4.6,-.18) -- (targets.west);
\draw[flow] (targets.east) -- (7.45,-.18);
\draw[flow] (9.65,-.18) -- (simulation.west);

\draw[feedback] (simulation.south) -- (10.65,-1.2)
    -- (6.175,-1.2) -- (targets.south);
\draw[feedback] (8.55,-1.2) -- (8.55,-.8);
\node[detail, text=loopOutline, inner sep=0pt] at (8.55,-1.47) {Robot state};
\end{scope}
\draw[feedback] (simulation.north) -- (10.65,\loopUpperY) -- (10.0,\loopUpperY);
\draw[feedback] (5.6,\loopUpperY) -- (4.6,\loopUpperY);
\end{scope}
\end{tikzpicture}%
\endgroup%
    \caption{Control flow in \agxcave.
    The manipulator (left) illustrates a task-space example of the general control architecture (right).
    An action specifies an end-effector target pose, inverse kinematics generates joint targets, and joint controllers send actuator commands through OpenPLX input signals.
    The physics solve computes the resulting joint efforts subject to actuator limits.}
    \label{fig:agxcave-control-loop}
\end{figure}

\agxcave separates the representation of policy actions from the control of the underlying actuators.
A policy can combine different action representations, with individual action terms interpreting portions of the policy output.
Joint-space and task-space action terms generate targets for the robot's joint controllers, while vehicle action terms use asset-specific control logic for commands such as speed and steering.
In both cases, control commands reach the simulated model through the input signals exposed by OpenPLX.
Figure~\ref{fig:agxcave-control-loop} illustrates how action terms process policy outputs once per environment step, while actuator control and state-dependent target updates run at each physics step.

\subsubsection{Action representations}
\label{sec:action-representations}
Control policies command robots through joint-space, Cartesian task-space, and machine-specific action representations.
Joint-space actions specify position, velocity, or effort targets for selected joints, with configurable scaling, offsets, and clipping.
For applications that require only two joint configurations, binary joint-position actions map a continuous action component to one of two predefined position targets, such as the open and closed configurations of a gripper.

Cartesian task-space actions command the motion of an end effector associated with a serial kinematic chain.
The chain defines the controlled joints and the base frame in which the policy specifies absolute or relative position and pose targets, linear velocities, or twists.
An independently configured inverse kinematics method converts position and pose commands into joint-position targets and linear velocity and twist commands into joint-velocity targets.
Since high-frequency task-space control often involves small incremental motions, differential inverse kinematics is a natural choice, with damped least squares and the pseudoinverse available as methods for inverting the manipulator Jacobian.
For applications that specify more distant target poses, such as scripted controllers for demonstration collection, \agxcave also supports the full-pose inverse kinematics solver provided through the Orocos Kinematics and Dynamics Library (KDL)~\cite{orocoskdl}.

Machine-specific action representations allow policies to command motion through interfaces suited to the machine's kinematics and operation.
Vehicle actions specify travel speed and steering, irrespective of whether the machine uses articulated steering or differential track motion.
Specialised crane control interfaces are common in forestry and material handling, where they simplify operation by allowing operators to command tip motion rather than coordinating individual boom joints~\cite{manner2017boomtip,hiab2018cranetip}.
To support such interfaces, \agxcave provides cylindrical boom-tip position and velocity actions that specify reach, height, and slew.
The action commands slew directly, while inverse kinematics computes the joint targets required for radial and vertical motion.

\subsubsection{Control}
\label{sec:control}
Joint-level controllers, configured as part of the robot asset, separate the generation of joint targets from the generation of actuator commands.
However, joint and actuator coordinates do not always coincide, as in excavator arms and crane booms, where linear actuators produce rotational motion through mechanical linkages.
To accommodate such mechanisms, \agxcave supports optional kinematic mappings that translate joint targets into actuator targets.
After any necessary mapping, implicit or explicit controllers process the actuator targets.

Implicit controllers pass position, velocity, or effort commands to AGX actuators.
AGX represents position actuation through stabilised and regularised holonomic constraints, and velocity actuation through velocity-level constraints.
The physics solver incorporates the actuator constraints into the dynamics solve, providing implicit control rather than requiring a separately evaluated effort law.
Configurable stiffness and damping parameters govern the actuator response, while effort limits bound the resulting forces and torques.
To account for further limitations in physical actuation, the controllers also support velocity limits and command delays.

Unlike implicit controllers, explicit controllers compute actuator efforts outside the dynamics solve.
The ideal proportional--derivative (PD) controller computes an effort command from joint position and velocity errors using configurable stiffness and damping gains, with an optional feedforward effort.

Some mechanisms, such as parallel-jaw grippers and excavator booms with paired hydraulic cylinders, involve multiple joints or actuators operating under a common command.
To accommodate such mechanisms, \agxcave provides mimic controllers that reproduce the output of another joint controller, with an optional sign reversal, without introducing additional action dimensions.

\subsection{Learning and Evaluation Workflows}
\label{sec:learning-workflows}

The Gymnasium-compatible interface provides a standard means of interacting with \agxcave learning environments.
Workflow adapters connect the environments to external learning libraries by accommodating their observation formats and execution loops, allowing policy training, demonstration collection, and evaluation to share the same simulation models and task definitions.

The Stable-Baselines3 (SB3)~\cite{raffin2021sb3} integration supports reinforcement learning through direct interaction with \agxcave environments using proximal policy optimisation (PPO)~\cite{schulman2017ppo} or soft actor-critic (SAC)~\cite{haarnoja2018sac}.
To accelerate experience collection, SB3 can run multiple environments in parallel in separate processes.
The workflow also supports optional observation and reward normalisation.
Alongside policy checkpoints, the workflow saves the environment and agent configurations and any normalisation statistics, allowing trained policies to be replayed and evaluated.

For imitation learning, \agxcave integrates LeRobot~\cite{cadene2024lerobot} to support demonstration collection, dataset-based policy training, and policy execution in simulation.
Demonstrations can originate from human teleoperation, trained reinforcement learning policies, real-world recordings, or a combination of these sources.
For demonstrations collected in simulation, the collector maps configured observations and actions to dataset features, including robot state, camera images, other sensor measurements, and natural-language task instructions.
The recorded observations can differ from those used to control the robot, provided that the action configurations are compatible.
For example, a reinforcement learning policy with access to privileged simulator state can generate demonstrations containing camera images for training a vision-based policy.
The resulting datasets can be used to train policies such as Action Chunking with Transformers (ACT)~\cite{zhao2023act}, Diffusion Policy~\cite{Chi-RSS-23}, and NVIDIA GR00T~\cite{nvidiaisaacgr00t}.

The action representation best suited to demonstration collection need not be the same as that used for policy training.
For example, an operator may prefer Cartesian task-space control during teleoperation, while the learned policy commands joint positions.
To reuse demonstrations across action representations, \agxcave can convert recorded actions between absolute and relative position or pose commands and between task-space and joint-space representations.

LeRobot policies can run synchronously within the simulation process or asynchronously through a separate policy server.
For computationally demanding policies, asynchronous inference allows the simulation client to execute a sequence of actions, called an action chunk, while the server predicts the next chunk from a new observation.

To simplify systematic experiments, both training workflows use Hydra~\cite{yadan2019hydra} for command-line configuration overrides and parameter sweeps.
Since SB3 collects experience directly from the simulation during training, its sweeps can vary physical properties and task settings alongside algorithm parameters.
With dataset-based training in LeRobot, sweeps can vary the choice of dataset and policy-specific parameters, such as the prediction horizon.

\begin{figure*}[!hb]
    \centering
    \input{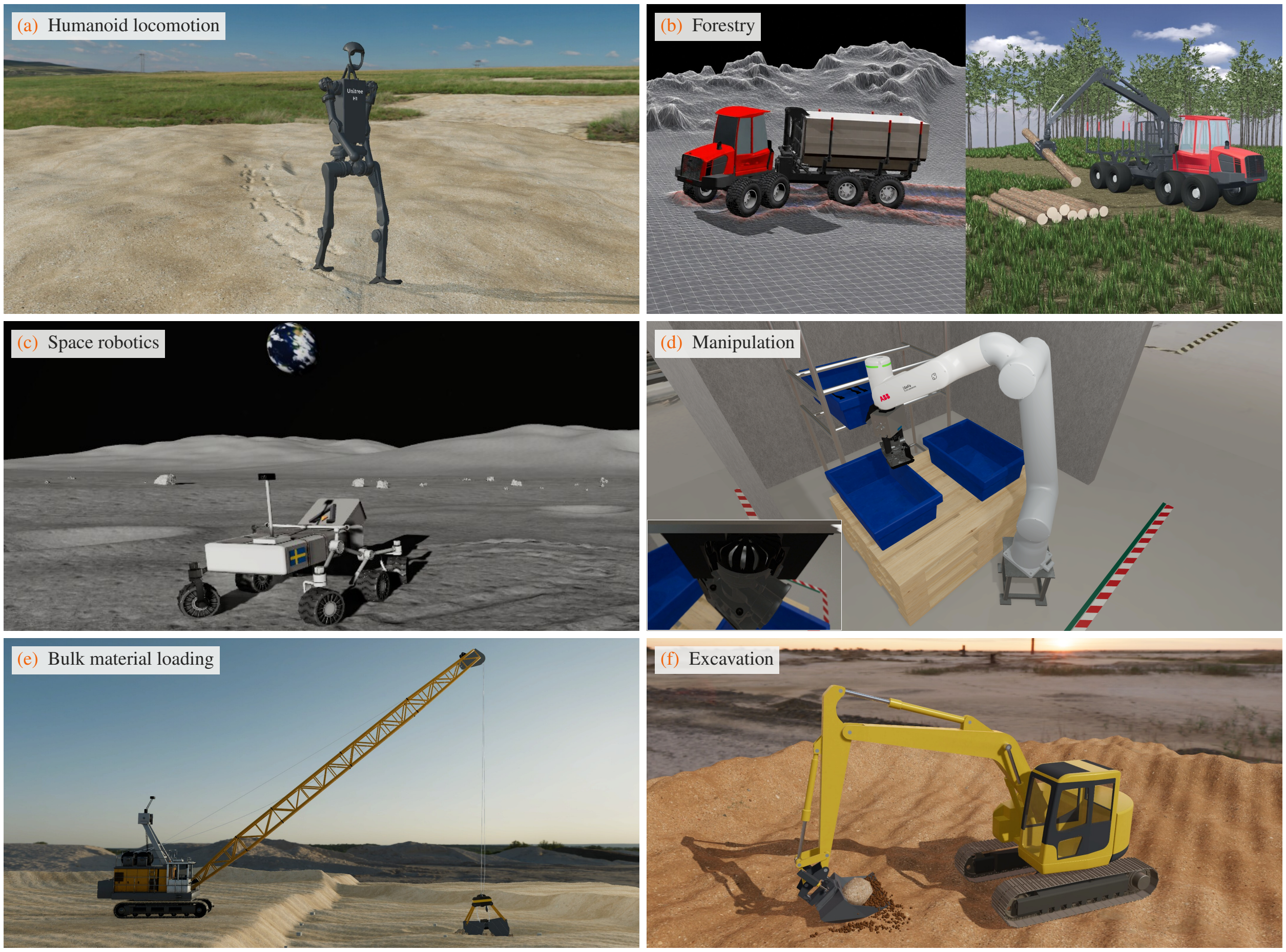}
    \caption{Overview of \agxcave environment families: (a) humanoid locomotion on rough, deformable terrain; (b) forestry, illustrated by forwarder navigation and log grasping; (c) space robotics, illustrated by lunar rover navigation; (d) manipulation, illustrated by a picking task; (e) bulk material loading, illustrated by a clamshell crane; and (f) excavation, illustrated by rock capturing.}
    \label{fig:learning-environments}
\end{figure*}

\section{Learning Environments}
\label{sec:learning-environments}

Figure~\ref{fig:learning-environments} illustrates different physical demands on robot control in selected \agxcave learning environments, from navigating rough terrain and maintaining balance on deformable sand to manipulating objects and soil, separately or together.
For robotic manipulation, we report demonstration collection in simulation, ACT policy training and evaluation, and a real-to-sim comparison of a recorded workcell trajectory.

\subsection{Humanoid Locomotion}
\label{sec:locomotion-environments}
The \taskname{Humanoid Locomotion} task uses a simulated Unitree H1 humanoid~\cite{unitreeh1} and supports both rigid ground and procedurally generated deformable terrain.
The \taskname{Velocity-tracking} task draws inspiration from Legged Gym~\cite{rudin2022leggedgym}.
The task supplies target forward and lateral velocities and a target turning rate, and the policy outputs position targets for the robot's 19 joints.
Alongside these commands, the policy observes the robot's base motion and orientation relative to gravity, joint positions and velocities, its previous action, gait phase, and foot contact.
The reward encourages velocity tracking, stable posture, and coordinated foot placement, and penalises large joint-position offsets and rapid changes in those offsets between control steps.

We first trained a locomotion policy on flat solid ground for 200 million environment steps using PPO.
As the robot improved its forward velocity tracking, the curriculum widened the range of forward velocity commands and shortened the gait period.
To adapt the policy to rough terrain, we continued training two variants from the same flat-ground checkpoint for a further 8.1 million environment steps each.
The solid-trained variant continued on rough rigid ground and the sand-trained variant on rough deformable sand represented by the multiscale terrain model.
Both used the same terrain generator and curriculum rules, which adjusted roughness based on episode completion and velocity tracking.

We expected a gait learned on rigid ground to transfer poorly to deformable sand because the soil yields underfoot.
To test this expectation, we evaluated both policies on the same 20 new sand terrains at each of two difficulty levels (2.5 and 5).
The 40-second command sequence included a figure eight at 0.55\,m/s, followed by lateral and backward walking.
An episode counted as complete if the robot remained upright and within the test area for all 40 seconds.

\begin{figure}[!hb]
    \centering
    \begin{minipage}[c]{0.56\linewidth}
        \centering
        \includegraphics[width=\linewidth]{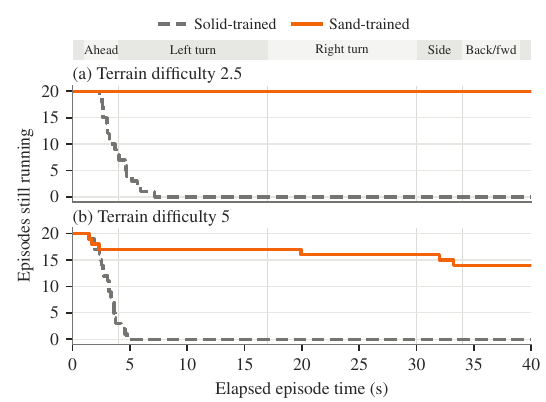}
    \end{minipage}\hfill
    \begin{minipage}[c]{0.425\linewidth}
        \centering
        \begin{tikzpicture}
            \node[anchor=north west, inner sep=0pt, outer sep=0pt] (trail) at (0,0)
                {\includegraphics[width=\linewidth]{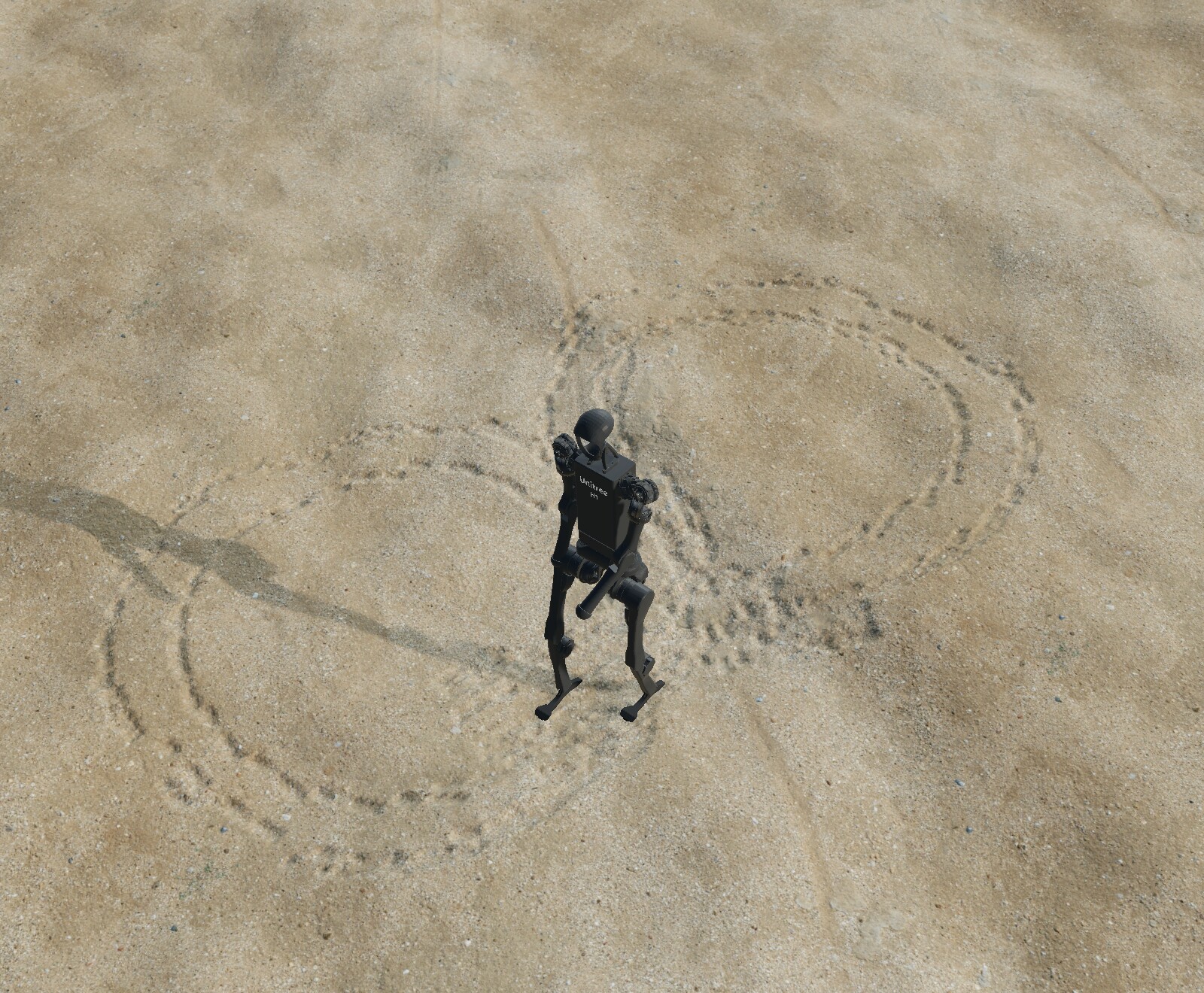}};
            \node[anchor=north west, inner sep=2pt, font=\small, fill=white,
                fill opacity=0.9, text opacity=1]
                at ([xshift=3pt,yshift=-3pt]trail.north west) {(c)};
        \end{tikzpicture}
    \end{minipage}
    \caption{Humanoid survival on deformable sand.
    (a, b) Number of episodes still running during the velocity command sequence at each terrain difficulty.
    (c) Footprint trail left by the sand-trained robot at difficulty 5.}
    \label{fig:h1-rough-terrain-survival}
\end{figure}

The sand-trained policy completed all 20 trials at difficulty 2.5 and 14 of 20 at difficulty 5 (see Figure~\ref{fig:h1-rough-terrain-survival}).
The solid-trained policy fell in every trial.

To understand how the sand-trained policy responds when a foot sinks, we compare it with its solid-trained counterpart in paired trials.
In each pair, we run each policy once from the same robot and soil state, selected when the robot is upright and a load-bearing foot is still sinking into the sand.
Across 20 terrain seeds, four sand roughness levels, and forward speed commands from 0.55 to 1.5\,m/s, we identify 369 starting states that meet these conditions.
A trial counts as a recovery if, over the next two seconds, the robot remains upright, travels at least half the commanded distance, and makes at least three alternating foot contacts.

\begin{figure}[!hb]
    \centering
    \includegraphics[width=\linewidth]{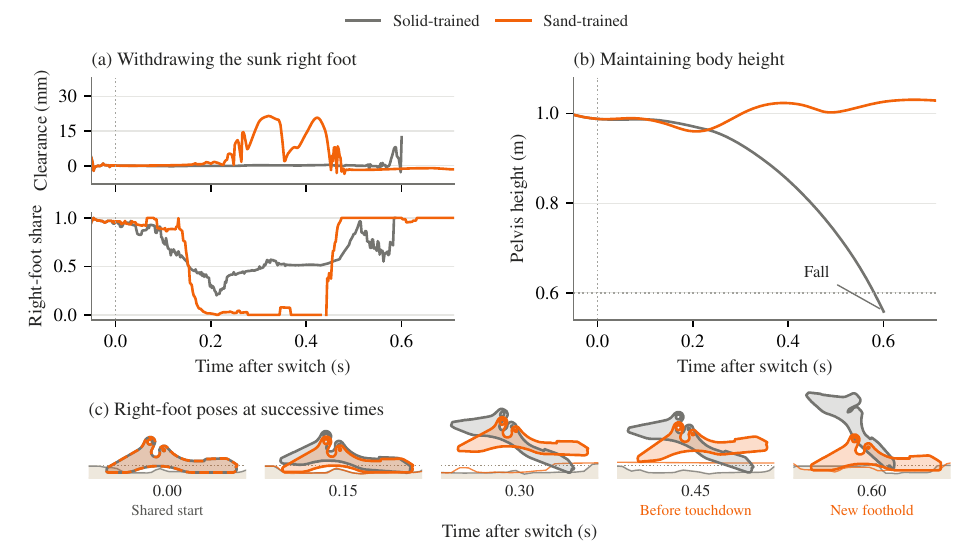}
    \caption{Example of recovery from the same sunk-foot state on deformable sand at difficulty 1 and a forward command of 0.55\,m/s.
    (a) Clearance is the minimum vertical gap beneath the right sole.
    A right-foot share of 1 means the right foot provides all measured upward support.
    (b) Pelvis height is relative to the local sand surface.
    (c) Side views are centred horizontally on each ankle.
    The sand-trained foot reaches a foothold about 0.76\,m ahead of its starting position, while the solid-trained foot pivots near its original footprint.
    Coloured lines trace the local sand surface, and the dotted line marks the original sand height at the starting footprint.}
    \label{fig:h1-sunk-foot-recovery}
\end{figure}

In 26\% of the eligible trial pairs, only the sand-trained policy recovers.
For these cases, we sum the upward contact forces for each foot from the common starting state until either robot frees its sunk foot or falls.
We then compare how the two policies distribute vertical load between the feet, as shown in Figure~\ref{fig:h1-sunk-foot-recovery}.
The comparison illustrates one recovery strategy learned by the sand-trained policy, in which the robot shifts support to its left foot as it pulls its right foot clear.
Over the same interval, the solid-trained policy keeps a greater share of support on the robot's right foot, and the robot later falls with its right toe still in the sand.

The results show that \agxcave can be used to train humanoid locomotion policies for rough terrain. More importantly, they suggest that when the ground deforms during training, it shapes the gait and walking strategy the policy learns.

\subsection{Forestry}
\label{sec:forestry-environments}
The forestry environments use a Komatsu 895 forwarder with articulated steering and eight wheels arranged in four bogies for mobility over rough terrain.
For log manipulation, the machine is equipped with a hydraulically actuated crane and a log grapple.
The simulation model has undergone detailed system identification and calibration~\cite{fälldin2026} against field operation data~\cite{Lundbaeck2026}, providing a common robot asset for research on forestry operations.

In the \taskname{Navigation} tasks, the agent controls the forwarder's speed and articulated steering.
Two predefined configurations, one with flat deformable terrain and the other with rigid terrain with substantial elevation changes, serve as starting points for navigation studies.
Researchers can adapt the terrain topography and soil properties to suit their experimental needs.

For log grasping, the agent controls the crane and grapple to pick up logs from a pile on deformable terrain.
Each log is a rigid body with configurable collision geometry, including cylindrical, polygonal, and overlapping-box cross-sections.
The geometry can also comprise segments with varying orientations and diameters to represent bent and tapered logs.
Two task variants use joint-velocity and boom-tip control of the crane, respectively.

While the simulation scenes and control interfaces are in place, the learning task configurations remain preliminary.
Both navigation and log grasping require further development of task-specific observations and rewards before policy training.

\subsection{Space Robotics}
\label{sec:space-robotics-environments}
In the domain of space robotics, the lunar navigation environment uses the Nomad rover, whose OpenPLX model includes a rocker--bogie suspension with a differential linkage, six driven wheels, and four steerable corner wheels.
The control interface converts target speed and curvature into coordinated wheel-speed and steering-angle commands using Ackermann geometry.

The rover operates under lunar gravity on either rigid or deformable terrain.
In both variants, procedural terrain generation combines crater fields with surface roughness and a randomly inclined background plane, producing new terrain for each episode.
The deformable variant uses the wheel--soil interaction model described in Section~\ref{sec:scene-terrain}.
Wheel sinkage, slip, and soil deformation influence the rover's motion, while displaced soil changes the terrain encountered by subsequent wheels.

The objective of the \taskname{Nomad Navigation} task is to reach a randomly sampled goal.
Policy observations combine goal displacement in the rover frame, chassis motion, projected gravity, steering angles, joint velocities, and previous actions.
The reward encourages progress towards the goal and successful arrival, while penalising abrupt action changes and elapsed time.
Episodes end when the rover reaches the goal, exceeds a tilt limit, approaches the terrain boundary, or exceeds the time limit.

\begin{figure}[htbp]
    \centering
    \newcommand{\nomadpanelheight}{0.269\linewidth}
    \begin{tikzpicture}
        \node[anchor=north west,inner sep=0pt] (panel) at (0,0)
            {\includegraphics[height=\nomadpanelheight]{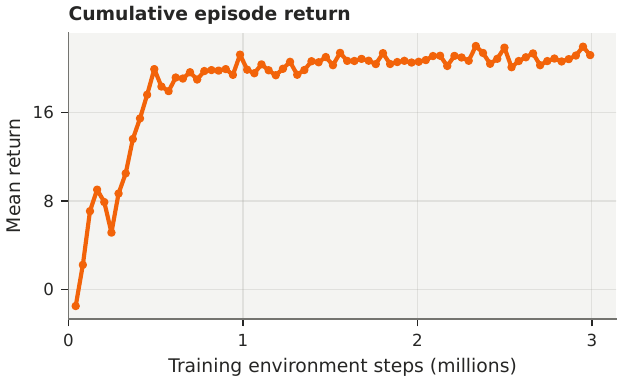}};
        \node[anchor=north west,inner sep=2pt] at (panel.north west) {\small (a)};
    \end{tikzpicture}\hspace{0.02\linewidth}%
    \begin{tikzpicture}
        \node[anchor=north west,inner sep=0pt] (panel) at (0,0)
            {\includegraphics[height=\nomadpanelheight]{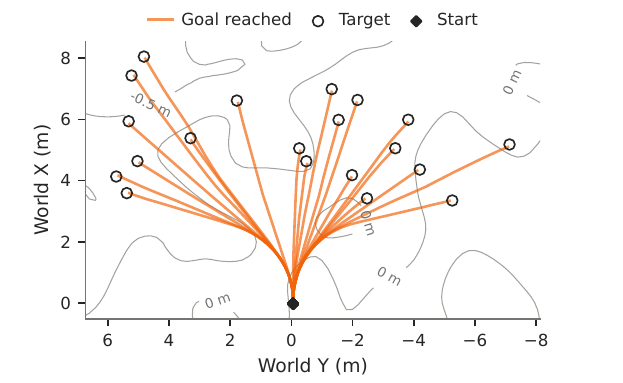}};
        \node[anchor=north west,inner sep=2pt] at (panel.north west) {\small (b)};
    \end{tikzpicture}
    \caption{\taskname{Nomad Rover Navigation}.
    (a) Cumulative episode return during one PPO training run, averaged over episodes completed in each logging interval.
    (b) All 20 evaluation trajectories, shown in orange over terrain elevation contours.
    Open circles mark the targets, and the filled diamond marks the common start.
    The rover reached a goal when the centre of its middle axle came within 0.10\,m of the target in the horizontal plane.}
    \label{fig:nomad-navigation}
\end{figure}

We trained a navigation policy with PPO for three million environment steps on procedurally generated deformable terrain.
The mean episode return rose sharply over the first half-million steps and largely levelled off thereafter (Figure~\ref{fig:nomad-navigation}(a)).
To evaluate the trained policy, we sampled 20 goals ahead of the rover on a fixed deformable terrain, and the rover successfully reached all of them (Figure~\ref{fig:nomad-navigation}(b)).

\subsection{Industrial Manipulation}
\label{sec:manipulation-environments}

The \emph{WARA environments} reproduce a physical workcell developed for a robotics challenge organised by the WARA Robotics research arena in collaboration with industry partners~\cite{wara-robotics-challenge-2026}. 
A serial robotic arm with a mounted gripper manipulates industrial parts of varying sizes and shapes, arranged in piles inside plastic crates. 
The environment variants provide joint-position control or relative task-space pose control, as well as observations of the robot state, the part's pose, 
and images from fixed overhead and wrist-mounted cameras.

\begin{figure*}
    \centering
    \begin{minipage}[t]{0.49\linewidth}
        \vspace{0pt}
        \centering
        \begin{tikzpicture}
            \node[anchor=north west,inner sep=0pt] (panel-a) at (0,0)
                {\includegraphics[width=\linewidth]{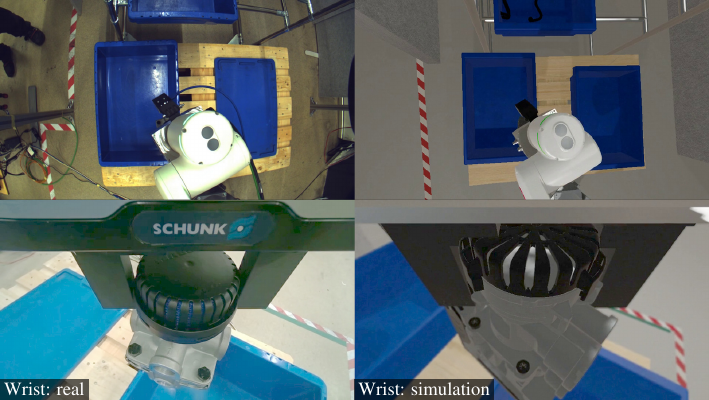}};
            \node[anchor=north west,inner sep=2pt,xshift=2pt,yshift=-2pt,
                fill=white,fill opacity=.9,text opacity=1]
                at (panel-a.north west) {\small (a)};
        \end{tikzpicture}
    \end{minipage}\hfill
    \begin{minipage}[t]{0.49\linewidth}
        \vspace{0pt}
        \centering
        \begin{tikzpicture}
            \node[anchor=north west,inner sep=0pt] (panel-b) at (0,0)
                {\includegraphics[width=\linewidth]{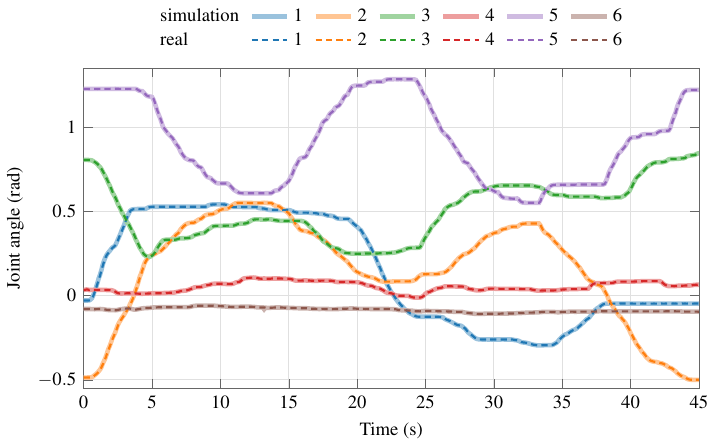}};
            \node[anchor=north west,inner sep=2pt,xshift=2pt,yshift=-2pt,
                fill=white,fill opacity=.9,text opacity=1]
                at (panel-b.north west) {\small (b)};
        \end{tikzpicture}
    \end{minipage}
    \caption{Real-to-simulation comparison for a recorded WARA manipulation trajectory.
    (a) Synchronised overhead and wrist-camera views at 20~s from the physical workcell and simulation.
    (b) Positions of the six arm joints during the replay; solid curves show the simulated positions, and dashed curves show the recorded positions.}
    \label{fig:wara-real-to-sim}
\end{figure*}

We assessed how the simulated workcell reproduces a physical manipulation trajectory through a real-to-sim comparison.
An operator controlled the physical robot using a handheld controller from a VR system to grasp and lift a part, 
and the recorded commands were subsequently replayed in simulation.
Figure~\ref{fig:wara-real-to-sim}(a) compares synchronised overhead and wrist-camera views of the physical and simulated workcells.
The recorded and simulated positions of the six robot joints closely overlap (Figure~\ref{fig:wara-real-to-sim}(b)), showing that the simulation reproduces the physical robot's response to the control commands.
This agreement supports collecting demonstrations in simulation to train policies intended for deployment on the physical robot.

To demonstrate the imitation-learning workflow, we set up a pick-and-place experiment in which the robot grasps an industrial part from one crate and places it in another.
A human operator collected 104 demonstration episodes in simulation using a gamepad.

Two ACT policies were trained on the same demonstrations.
The first received RGB images from the overhead and wrist-mounted cameras shown in Figure~\ref{fig:wara-real-to-sim}(a),
along with joint positions, joint velocities, and the end-effector pose in the robot base frame.
It commanded relative end-effector poses and gripper opening or closing.
Before training the second policy, we used the action-conversion utilities to convert the recorded relative end-effector pose commands to absolute joint-position targets.
Additionally, we simplified the perception problem by using the part's pose directly from the simulation state instead of camera images.

During both collection and evaluation, the part's mass ranged from 0.8 to 1.2\,kg, and its initial pose varied within $\pm 0.12$\,m in $x$ and $\pm 0.06$\,m in $y$ about the nominal starting position, with yaw from $-\pi$ to $\pi$.
A trial was successful when the part remained at rest inside the destination crate, below its rim and with the gripper open, for 25 consecutive steps (0.5\,s) before the 500-step limit.
The first policy completed the task in 98 of 100 evaluation trials in simulation, and the second in 99 of 100.
The results illustrate how the same demonstration dataset can be reused to train successful policies with different observation and action representations.
How well the learned policies transfer to the physical robot remains unknown.

\subsection{Bulk Material Loading}
\label{sec:clamshell-crane}
The \taskname{Bulk Material Loading} task uses a tracked crane with a wire-suspended clamshell bucket to manipulate bulk material on deformable terrain.
Holding and closing ropes connect the crane to the grab and are modelled as flexible elements with adaptive resolution.
Actions command slewing, boom motion, track motion, hoisting, and opening or closing of the grab.
In its current preliminary configuration, the task uses the grab position as an observation and a placeholder reward.

\subsection{Excavation}
\label{sec:excavation-environments}
\label{sec:experiment-discussion}
Excavation involves several learning problems that depend on the coupled dynamics of the machine, soil, and objects.

The excavation environments share an OpenPLX model of the Komatsu PC138US excavator derived from CAD geometry, with joint ranges and effort limits based on manufacturer specifications, and actuator delays and response to joint velocity commands calibrated against experimental data from free-space motions of the physical machine.

The tasks reuse joint-velocity action terms for the boom, arm, and bucket-curl joints, with cabin slew included where required.
The joint controllers map angular velocity targets to linear velocity targets for the cylinder actuators using the kinematic mappings described in Section~\ref{sec:control}.
Common observations include joint positions and velocities, bucket-tip position and velocity relative to the cabin, and previous actions.
Additional reusable observation terms provide actuator effort and cabin pitch, while reusable reward terms penalise abrupt action changes and high actuator efforts and encourage desired bucket orientations.
Each task combines these components with observations, rewards, and termination conditions specific to its objective.

Not all excavation tasks involve digging into soil.
In \taskname{Reaching}, the agent learns to track spatial targets with the bucket tip, with rewards emphasising tracking accuracy and control regularisation.
The \taskname{Dumping} task instead focuses on moving a loaded bucket towards a truck bed and emptying it.
Policies trained in both tasks can serve as skills in more complex learning problems, such as repeated truck loading.

For more complex learning problems involving soil interaction, we investigate how soil properties affect the ability to capture and lift rocks in \taskname{Rock Capturing}, how they influence learned digging behaviour in \taskname{Bucket Filling}, and how learned skills can be combined to accomplish a long-horizon task in which the excavator progressively reshapes the terrain in \taskname{Repeated Truck Loading}.

\subsubsection{Rock Capturing}
\label{sec:excavation-results}
\label{sec:rock-capturing-results}
\label{sec:protocol}

In \taskname{Rock Capturing}, an excavator scoops a loose rock off the ground and lifts it to a height of 1.5\,m.
The 121\,kg rock rests on deformable sand, so the bucket must cut through the soil to pass beneath it, and the rock can roll, slide, or fall out as it is lifted.

In addition to the common observations, the policy observes actuator effort, cabin pitch, and the rock's position relative to the cabin.
The task-specific reward terms favour reaching beneath the rock, lifting it to the target height, and keeping it still there, and penalise digging too deep and tilting the machine.

Episodes run to their time limit, so the policy must keep holding the rock.
They end early only if the bucket goes more than 1\,m below the ground or pushes the rock more than 0.7\,m sideways.

Every reset draws a new scene, with distances measured forward from the machine's base: the rock is dropped onto flat sand, 2.4 to 5.5\,m ahead; the bucket tip starts about 6\,m ahead and more than 2\,m above the ground; and the actuators respond with delays of 0.10 to 0.30\,s.

The policy was trained with PPO for 5.2 million environment steps, in episodes of 26.7\,s.
Training starts from an easier scene, with the rock 3.7 to 3.9\,m ahead and the bucket near the ground.
When more than half of the last 20 episodes end with the rock above 1.3\,m, the curriculum takes a step towards the full scene, so that the full scene is reached after five steps.

\begin{figure}[!hb]
    \centering
    \includegraphics[width=\linewidth,trim=0bp 12bp 0bp 9bp,clip]{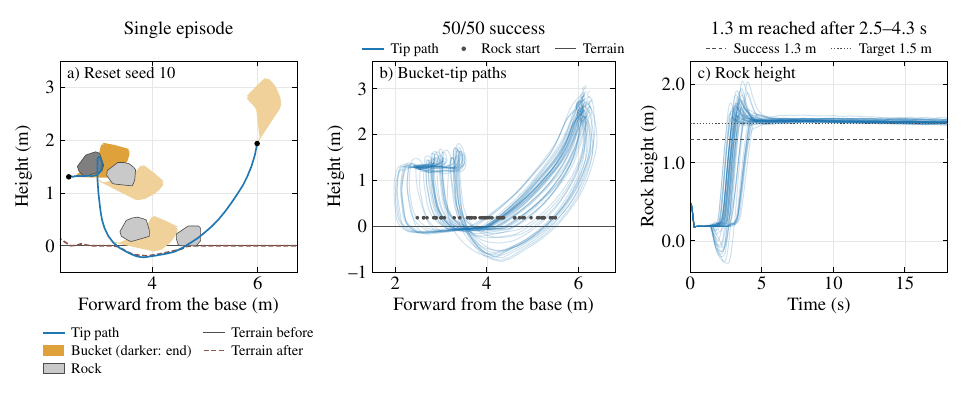}
    \caption{\taskname{Rock Capturing} with the PPO policy in 50 episodes.
    (a) A single episode, showing the bucket and rock at selected moments and
    the terrain profile before and after the episode.
    (b) Bucket-tip paths; dots mark where each rock settled after being dropped
    at the start.
    (c) Height of the rock's centre of mass over time; the dashed line marks
    the 1.3 m success height and the dotted line the 1.5 m target. Heights
    are measured from the ground and forward distances from the machine's base.}
   \label{fig:rock_cycle}
\end{figure}

The policy was evaluated with deterministic actions in 50 episodes of 18\,s.
An episode counts as a success if the rock's centre of mass stays at least 1.3\,m above the ground for 6.7\,s.
The policy succeeded in all 50, and the rock first passed 1.3\,m after 2.5 to 4.3\,s.
In each episode the bucket descends, drags towards the machine so that its cutting edge passes beneath the rock, and curls and lifts with the rock inside (Figure~\ref{fig:rock_cycle}).
In 14 episodes the rock first dropped up to 0.49\,m into the cut before the bucket lifted it out.

\begin{figure}[!ht]
    \centering
    \includegraphics[width=\linewidth]{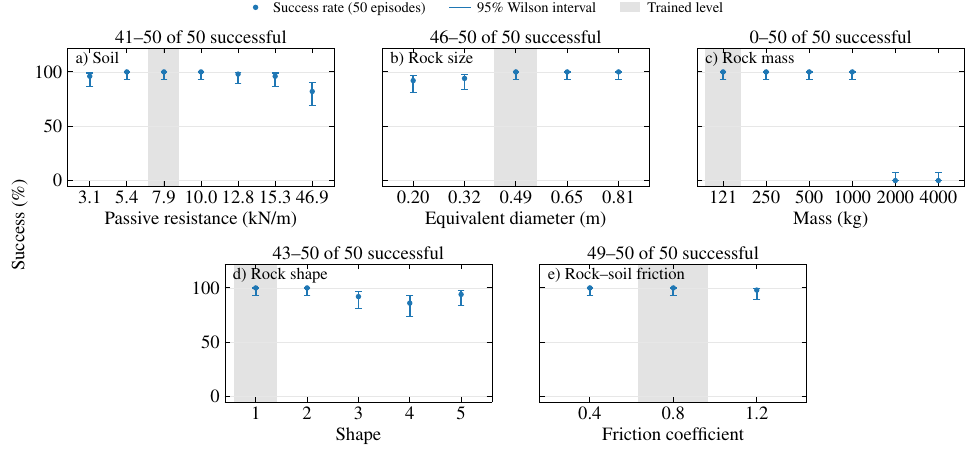}
    \caption{Success of the \taskname{Rock Capturing} policy with one property of the soil or rock changed at a time, in 50 episodes per value with 95\% Wilson intervals; shading marks the trained value.
    (a) Seven soils with cohesion up to 18\,kPa and internal friction angles of 15 to 44$^\circ$, ordered by passive earth resistance at 0.5\,m depth, which combines cohesion, friction angle, and density.
    (b) Rock size, given as the diameter of a sphere of equal volume.
    (c) Rock mass, increased by raising the density at the trained size.
    (d) Four other rock shapes at the trained scale, with masses of 74 to 176\,kg; shape 1 is the trained shape.
    (e) Friction coefficient between rock and soil.}
    \label{fig:rock_factors}
\end{figure}

Training used one soil and one rock.
In \agxcave, soil, rock, and contact properties are scene settings, so a trained policy can be stress-tested under conditions it never saw by changing one setting at a time.
Figure~\ref{fig:rock_factors} shows such a test, with 50 episodes for each value.
Rock size, shape, and friction barely change the outcome: rocks of 0.20 to 0.81\,m in diameter, four unseen shapes, and friction coefficients of 0.4 and 1.2 give at least 43 successes.
The policy held rocks of up to 1000\,kg, more than eight times the training mass, in all 50 episodes; it lifted a 2000\,kg rock above 1.3\,m in 36 episodes but held it in none.
On six of seven soils it succeeded in at least 48 episodes, and on the most resistant, a cohesive clayey soil, in 41.

\subsubsection{Bucket Filling}
\label{sec:bucket-filling-results}

In \taskname{Bucket Filling}, an excavator digs into soil, fills its bucket, and lifts it out.
The soil deforms, separates, and accumulates in the bucket, as computed by the terrain model in Section~\ref{sec:scene-terrain}~\cite{servin2021terrain}, so the forces on the bucket change as it digs and fills.

The task augments the common observations with terrain heights ahead of the machine from a height scanner, actuator effort, and cabin pitch.
The task-specific rewards favour soil accumulation in the bucket and successful episode completion, and penalise episodes that end in failure.


The task has a difficulty between 0 (easy) and 1 (hard), with a curriculum increasing or decreasing the difficulty depending on evaluation success during training.
The difficulty sets how rough the terrain is and what ends an episode successfully.
For maximum reward the bucket must be curled and at least a quarter full in the easy setting, and at least half full and lifted 0.8\,m above the ground in the hard setting.
An episode can also succeed with a partially filled bucket, but with only half the reward.
Episodes otherwise end at a 40\,s time limit or when the bucket or machine base moves too fast.

Every reset draws a new scene: a terrain with the difficulty's roughness, a flattened patch under the machine tilted by up to 5$^\circ$, in some episodes an existing trench up to 0.5\,m deep, soil cohesion of 0--20\,kPa and internal friction angle of 10--50$^\circ$, a bucket--soil friction coefficient of 0.1--1, and a bucket start 2--4.5\,m ahead with its tip 0.2\,m above the highest ground under the bucket.

\begin{figure}[!ht]
    \centering
    \includegraphics{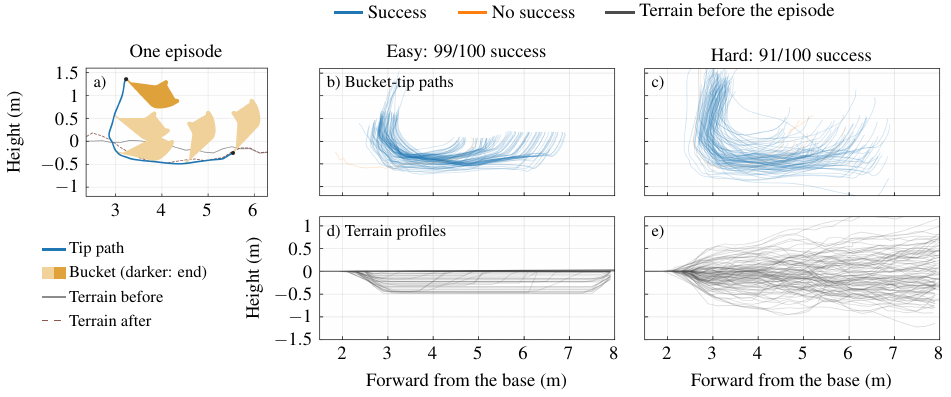}
    \caption{Bucket-filling cycles from 100 easy and 100 hard evaluation episodes.
    (a) One successful hard episode, showing the bucket at five moments, its tip path, and the terrain profile before and after the episode.
    (b, c) Bucket-tip paths in the easy and hard settings; blue denotes success, and orange denotes failure.
    (d, e) Initial terrain profiles for the corresponding episodes in (b) and (c).
    The easy terrain is flat except for an existing trench in some episodes, whereas the hard terrain is rough.
    Lines are drawn with transparency so that recurring paths and profiles appear darker.
    Forward distances are measured from the machine base and heights are relative to the ground immediately ahead of the machine.}
    \label{fig:trenching_cycle}
\end{figure}

A PPO policy, trained with SB3 for 19 million environment steps, was evaluated with deterministic actions in 100 easy and 100 hard episodes.
The policy succeeded in 99 easy episodes; the remaining episode reached the 40\,s time limit.
It succeeded in 91 hard episodes; eight failures ended when the bucket moved too fast, and one ended because of excessive machine-base motion.
The successful episodes follow a recurring cycle in which the bucket descends into the soil, drags towards the machine, and curls and lifts, leaving the terrain altered (Figure~\ref{fig:trenching_cycle}).
The hard paths spread more widely than the easy ones, because the rough terrain varies where the bucket enters and leaves the soil.

\begin{figure}[!hb]
    \centering
    \includegraphics{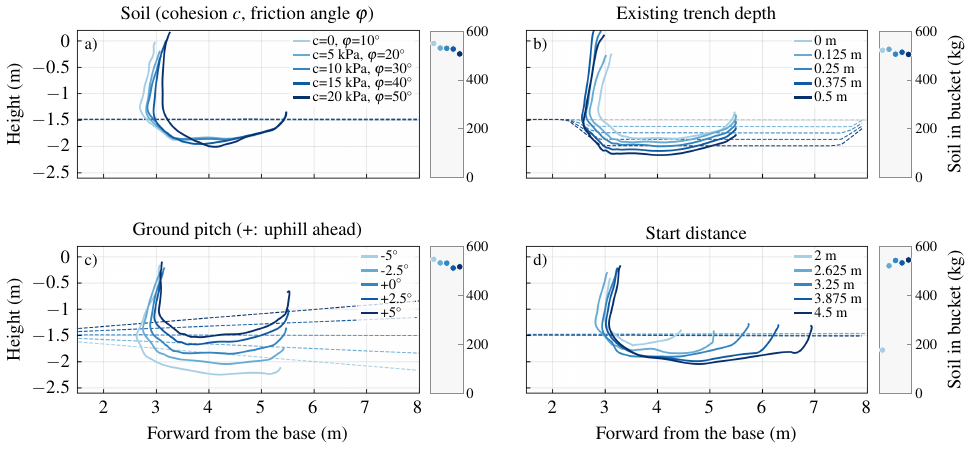}
    \caption{The \taskname{Bucket Filling} policy with one factor changed at a time from a fixed scene, with one episode per value at difficulty 1: (a) paired soil cohesion and internal-friction settings, (b) depth of an existing trench, (c) ground pitch (positive values tilt the ground uphill ahead), and (d) bucket start distance.
    Solid lines show bucket-tip paths, and dashed lines show the terrain profile before each episode.
    The strip to the right of each panel shows the soil mass in the bucket at the end of each episode, one dot per value, coloured as its path.}
    \label{fig:trenching_factors}
\end{figure}

The randomised episodes vary terrain, soil, and start position together, so the effect of each cannot be separated in Figure~\ref{fig:trenching_cycle}.
Figure~\ref{fig:trenching_factors} therefore starts from one fixed scene and changes one factor at a time.
The fixed scene has flat ground without an existing trench, soil with cohesion 10\,kPa and internal friction angle 30$^\circ$, a bucket--soil friction coefficient of 0.55, and the bucket 3\,m ahead, at difficulty 1.
Increasing cohesion and internal friction angle produces a deeper and shorter tip path, while an existing trench or tilted ground shifts the cycle with the ground surface, and a more distant start shifts it outwards.
All 20 episodes satisfy one of the task's success conditions.
Nineteen end with a full bucket holding 505--550\,kg of soil; at the shortest start distance of 2\,m, the episode instead ends with a partially filled bucket holding 177\,kg.
Across the soil settings, the final mass decreases from 550\,kg for the least cohesive, lowest-friction soil to 507\,kg for the most cohesive, highest-friction soil.

\subsubsection{Repeated Truck Loading}
\label{sec:truck-loading-environments}

In \taskname{Repeated Truck Loading}, an excavator loads soil from a pile into a truck bed.
It has 60\,s to move as much soil as it can, which takes several loads.
Every dig reshapes the pile, so each load starts from a different surface.

Each loading cycle needs three motions, each performed by a pretrained skill.
The dig, dump, and return skills use policies trained in \taskname{Bucket Filling}, \taskname{Dumping}, and \taskname{Reaching}, respectively.
A high-level policy decides once per second which skill to execute, and the chosen skill commands the joint velocities.

Since the high-level policy selects among pretrained skills, each skill can be improved and replaced independently, as long as its inputs and outputs remain the same.
The high-level policy only needs to learn when to use each skill, rather than how to perform the individual motions.

To choose a skill, the high-level policy observes the joint positions and velocities and the bucket position.
It also observes the soil in the bucket and in the truck, the active skill, the time left, the progress of the dump, and the distance to the digging pose.
The rewards favour soil delivered to the truck and soil gained in the bucket.
They penalise spilled soil, soil left in the bucket after a dump, and commands to turn the cabin while the bucket is near the ground.

At every reset, a sand pile 0.8 to 2.2\,m high is placed 4\,m ahead of the machine.
The truck bed stands 4.4 to 5.6\,m away, 60 to 120$^\circ$ to the left of straight ahead, with its rim 2.2\,m above the ground.
The actuator delays are drawn anew as well.

\begin{figure}[!hb]
    \centering
    \includegraphics[width=\linewidth]{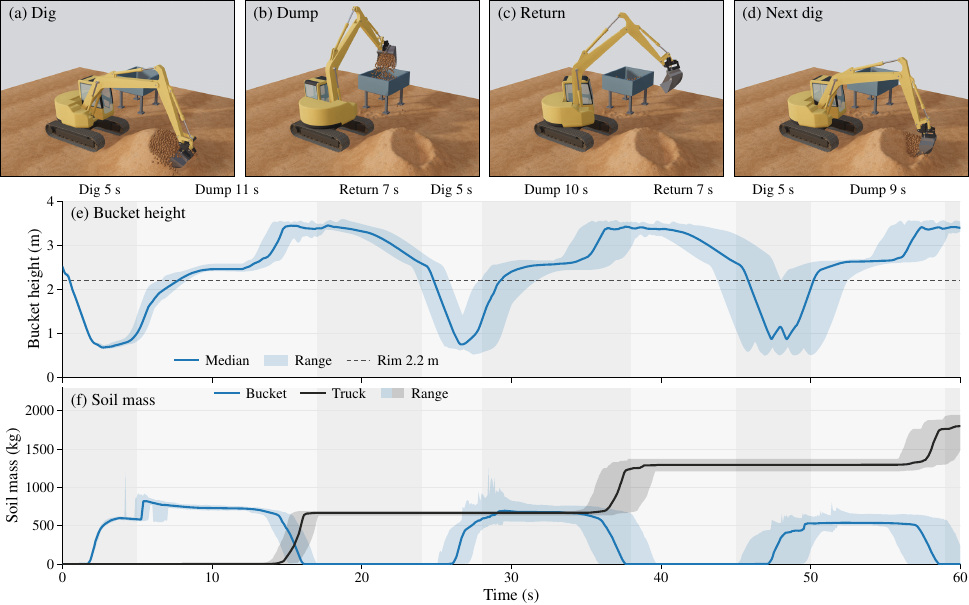}
    \caption{\taskname{Repeated Truck Loading} with the high-level policy.
    (a) to (d) The first dig, dump, and return, followed by the start of the next dig, from a separate replay with a 9\,cm terrain grid.
    (e) Bucket height and (f) soil mass in the bucket and in the truck over the 100 episodes of 60\,s in the fixed scene, where lines show the median and coloured bands the range.
    The grey bands in the background mark the active skill from its median start to its median end, with its median duration given above.
    The dashed line in (e) is the rim of the truck bed, 2.2\,m above the ground.
    The bucket mass counts only the soil inside the bucket during a dig and all soil resting on it afterwards.}
    \label{fig:truck_loading_cycle}
\end{figure}

The high-level policy was trained with PPO, like the skills, for about 2.5 million decisions in scenes drawn from these ranges.
We evaluated it with deterministic actions in 100 episodes of one fixed scene, with a 1.5\,m sand pile and the truck bed 5\,m away at 90$^\circ$, so that the episodes differ only in the actuator delays.
Because an episode has no success condition, we report the soil in the truck after 60\,s, which was 1496 to 1948\,kg with a median of 1801\,kg.
Although no rule or reward prescribes the order of the skills, the policy repeats dig, dump, and return in that order in every episode (Figure~\ref{fig:truck_loading_cycle}).

\begin{figure}[!hb]
    \centering
    \includegraphics[width=\linewidth]{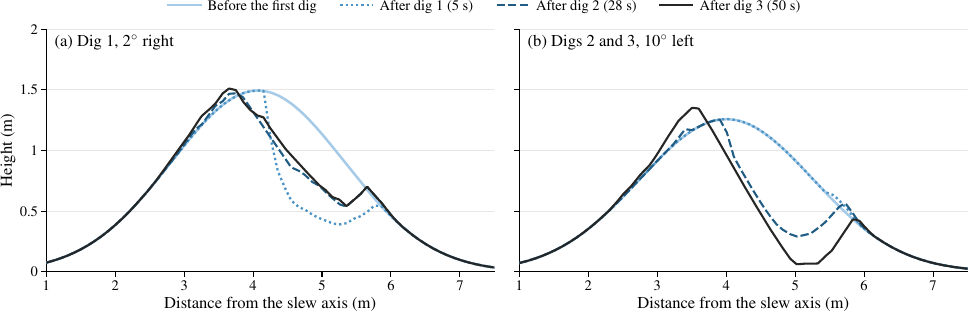}
    \caption{The sand pile in one episode of the fixed scene, shown as height profiles along two lines from the slew axis: (a) along the first dig, 2$^\circ$ to the right of straight ahead, and (b) along the second and third digs, 10$^\circ$ to the left.
    The trench of the first dig partly fills again because loosened soil and soil from the heaped bucket fall back, while the second and third digs start where the pile is untouched and cut down to the ground.}
    \label{fig:truck_pile}
\end{figure}

Each dig also changes the pile that the next one finds (Figure~\ref{fig:truck_pile}).
In the episode shown, the first dig cuts a trench, and the next two digs start further left, where the pile is still untouched.
The loads nevertheless become smaller from dig to dig, with medians of 668, 631, and 525\,kg, and the third reaches the truck only in the last seconds of the episode.

\begin{figure}[!hb]
    \centering
    \includegraphics[width=\linewidth]{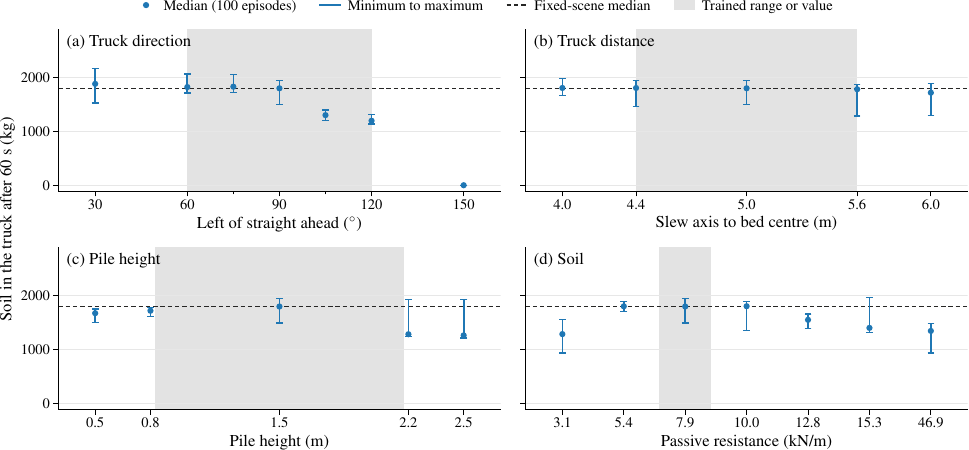}
    \caption{Soil in the truck after 60\,s when one setting of the fixed scene is changed, with 100 episodes for each value.
    Dots show the median and bars the range, the dashed line is the median of the fixed scene, and the grey shading marks the range or value used in training.
    The settings are (a) the truck direction, in degrees to the left of straight ahead, (b) the truck distance from the slew axis to the centre of the truck bed, (c) the height of the sand pile, and (d) the seven soils of Figure~\ref{fig:rock_factors}(a), ordered by passive earth resistance.}
    \label{fig:truck_factors}
\end{figure}

Because the third load reaches the truck near the end of the episode, even a small increase in cycle duration can prevent its delivery.
In \agxcave, the truck position, the pile, and the soil are scene settings, so we could test this by changing one of them at a time, with 100 episodes for each value (Figure~\ref{fig:truck_factors}).
The truck distance hardly matters, since the median stays between 1720 and 1807\,kg from 4.0 to 6.0\,m.
The truck direction matters most: from 30 to 90$^\circ$ the truck still receives three loads, whereas at 105 and 120$^\circ$ the bucket has further to turn and only two loads arrive, with medians of 1302 and 1198\,kg.
At 150$^\circ$, which lies outside the trained range, the dump misses the truck bed altogether.
The pile height has a similar effect, as piles of 0.5 and 0.8\,m still give three loads while piles of 2.2 and 2.5\,m mostly give two.
Finally, the policy delivers as much on a looser sand and on gravel as on the trained sand, but only 1289 to 1554\,kg on the four other soils.

\section{Conclusion}
\label{sec:conclusion}

The selected learning environments demonstrate that \agxcave supports both RL and imitation learning across a range of applications involving complex machine dynamics, contact interactions, and deformable terrain.
They illustrate how physical models can be reused across tasks and, in particular, the benefits of varying terrain conditions during policy training and evaluation.

Our results show that the physical response of soil shapes what policies learn and how they perform in simulation, whether the robot is moving material or relying on the ground for support.
When robots reshape the terrain through their actions, the resulting changes also determine the physical conditions for subsequent interactions.

In excavation, the learned digging strategy varies with soil strength, and rock capturing is least successful on the most resistant soil tested.
During repeated truck loading, the digging policy continues to fill the bucket as successive digs reshape the soil pile, while the amount of soil delivered to the truck depends on soil properties, pile height, and truck position.
In humanoid locomotion, training on deformable terrain leads to a gait better adapted to yielding ground, helping the robot sustain walking even when a foot sinks.

The benefit of modelling soil interactions in detail for sim-to-real transfer remains uncertain.
Simpler models can generate substantially more training experience within the same computational budget~\cite{truong2023rethinkingSim2Real}, and policies trained with simpler terrain models transfer successfully to physical machines~\cite{lee2020quadrupedalLocomotion}.
A key question for future research is whether policies trained for robustness across a broad range of simulated conditions, some of which may be physically implausible, can realise the full potential of the machine in its intended operating conditions.
\agxcave provides a framework for investigating this question by allowing researchers to vary the level of physical detail in the terrain model while keeping the learning task fixed.

\section{Acknowledgements}
\label{sec:acknowledgements}
This work was supported in part by Horizon Europe Project XSCAVE under Grant 101189836.

\bibliographystyle{IEEEtran}
\bibliography{references}

\end{document}